\documentclass{article}
\usepackage{arxiv}
\usepackage[utf8]{inputenc}
\usepackage[T1]{fontenc}
\usepackage{microtype}

\usepackage{amsmath,amsfonts,bm}

\def\eqref#1{equation~\ref{#1}}

\def\1{\bm{1}}

\DeclareMathAlphabet{\mathsfit}{\encodingdefault}{\sfdefault}{m}{sl}
\SetMathAlphabet{\mathsfit}{bold}{\encodingdefault}{\sfdefault}{bx}{n}

\usepackage{amsfonts,amsmath}
\usepackage{nicefrac}
\usepackage{enumitem,booktabs,graphicx,array}
\usepackage[table]{xcolor}
\definecolor{blue}{HTML}{1E88E5}
\usepackage[skip=0pt]{caption}
\usepackage{subcaption}
\usepackage{wrapfig}
\usepackage[authoryear,round]{natbib}
\usepackage{url}
\usepackage{hyperref}
\hypersetup{pdftitle={ProcessLID: Step-wise Internal Reward in LLM Reasoning via Local Intrinsic Dimension},pdfauthor={Langxing Bai, Fan Yin, Jiao Sun, Kai-Wei Chang}}

\title{ProcessLID: Step-wise Internal Reward in LLM Reasoning via Local Intrinsic Dimension}
\author{
    Langxing Bai\thanks{Corresponding author: \href{mailto:danielblx@g.ucla.edu}{\texttt{danielblx@g.ucla.edu}}}\\
    Department of Computer Science\\
    University of California, Los Angeles\\
    \And
    Fan Yin\\
    Department of Computer Science\\
    University of California, Los Angeles\\
    \AND
    Jiao Sun\\
    Google Deepmind\\
    \And
    Kai-Wei Chang\\
    Department of Computer Science\\
    University of California, Los Angeles\\
}

\begin{document}

\maketitle

\begin{abstract}
Accurate {step-level} correctness signals are key to reliable LLM mathematical reasoning. Prior work either invokes external judges or Process Reward Models at inference time, incurring heavy compute, or leverages internal representations but yields outcome-level signals without step-wise granularity. We introduce $\mathbf{ProcessLID}$, a training-free, representation-based method grounded in local intrinsic dimension that produces step-level correctness signals. Across six models on four math benchmarks, ProcessLID attains the state-of-the-art step-level and outcome-level performance and remains competitive in inference-time settings. Lastly, we provide analyses explaining the effectiveness of our methodology.
\end{abstract}

\section{Introduction}

\begin{wrapfigure}[12]{r}{0.5\textwidth}
  \vspace{-15pt}
  \centering
  \includegraphics[width=\linewidth]{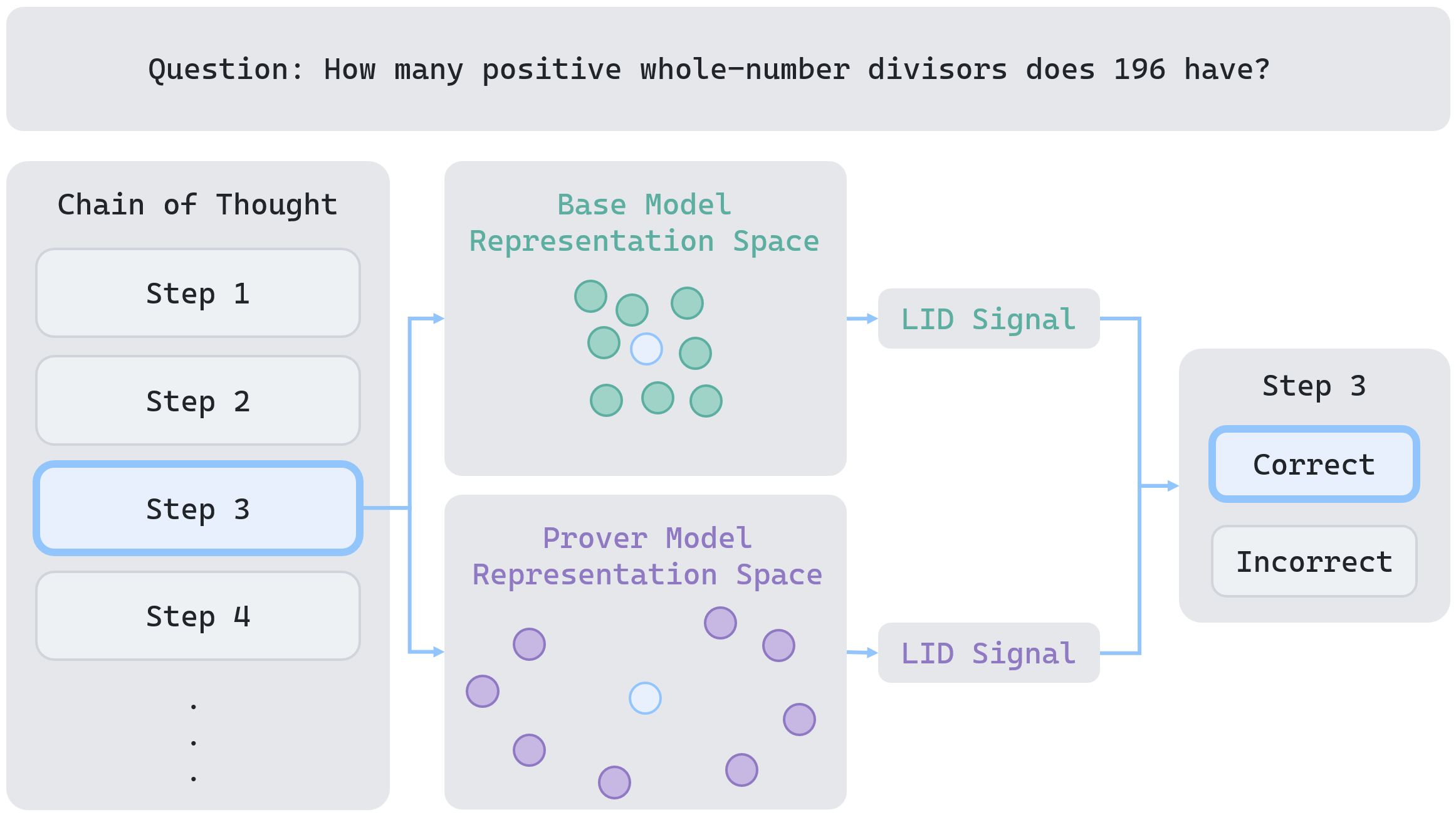}
  \caption{Illustration of ProcessLID}
\end{wrapfigure}

LLM mathematical reasoning underpins applications from education to scientific discovery. Recent work shows that enabling multi-step reasoning is central to solving challenging math problems \citep{wei2023chainofthoughtpromptingelicitsreasoning,deepseekai2025deepseekr1incentivizingreasoningcapability}. However, LLMs remain prone to logical errors within long Chain of Thought (CoT), a trajectory of multiple reasoning steps \citep{lightman2023letsverifystepstep}.

To mitigate this issue, a prominent approach trains Process Reward Models (PRMs) on large collections of labeled steps to assign scalar rewards that reflect the validity of a reasoning step \citep{lightman2023letsverifystepstep}. PRMs provide reliable step-level correctness signals, but this approach has two limitations. First, training strong PRMs and obtaining step-level labels through human annotation or Monte Carlo estimation is cost- and compute-intensive \citep{wang2024mathshepherdverifyreinforcellms}. Second, PRMs can struggle to generalize even within the domain they were trained on when task difficulty shifts \citep{zhu2025retrievalaugmentedprm}.

Motivated by these costs and robustness concerns, internal signals from LLMs have been investigated to estimate reasoning step correctness produced by the LLM itself. One line uses logit distributions to form uncertainty-based signals such as entropy or confidence \citep{hendrycks2016baseline,guo2017calibration,xie2024ats,huang2025reppl}. These distributions often quantify uncertainty or consistency rather than correctness and can be miscalibrated under out-of-distribution inputs \citep{desai2020calibration,farquhar2024semanticentropy}. Another line aggregates embeddings produced by LLMs over an entire CoT to form outcome-level scores \citep{chen2024inside,grewal2024semantic}. However, representation-based approaches rarely produce signals at step-level granularity, and some rely on representation geometry heuristics that do not transfer consistently across models. 

We ask a focused question: can we obtain a training-free, step-level correctness signal?

In this paper, we present $\mathbf{ProcessLID}$, an internal representation based and training-free correctness signal that operates at step-level\footnote{We use “step” and “process” interchangeably; both refer to the an intermediate reasoning step within a CoT.}
 granularity. The method is grounded on the concept of Local Intrinsic Dimension (LID), which quantifies the complexity of the distribution that a representation lies in. Prior work in short Question-Answering (QA) settings shows that embeddings of correct answers generated by LLMs tend to have lower LID values than incorrect ones~\citep{yin2024}. This is because incorrect answers are sampled from fabricated model distribution, which is typically more complicated than natural language distribution, and thus has higher intrinsic dimensions. Building upon similar intuition, we hypothesize that LID is also informative for the correctness of CoTs in mathematical reasoning: along a correct prefix\footnote{We use prefix to denote a partial CoT consisting of the first $j$ steps of a trajectory.}, each step introduces constraints (e.g., fixing a method or simplifying expressions) that narrow the remaining solution space, compressing the reachable representation states near the prefix and yielding lower LID; incorrect prefixes introduce contradictions or irrelevant branches that expand plausible continuations, leading to higher LID.

Building on this intuition, we introduce two innovations to make LID effective at the step level: (i) we compare LID of the CoT before and after adding a step to isolate that step’s correctness, and (ii) we compute a complementary LID signal using a prover LLM that is distinct from the generator. Across six models and four math benchmarks, ProcessLID achieves an average improvement of $7.33\%$ under AUROC over strong baselines and remains competitive in inference time settings.

Our contributions can be summarized as follows:
\begin{enumerate}[topsep=0pt,itemsep=0ex,partopsep=0ex,parsep=1ex,align=left, leftmargin=*]
    \item We propose ProcessLID, a training-free, step-level correctness signal based on LID.
    \item We show that our method demonstrates state-of-the-art performance across six models and four math benchmarks in both step-level and outcome-level settings.
    \item We show that our method is competitive with a strong reward model in inference time settings.
    \item We provide interpretability analyses that explain the effectiveness of our design choices.
\end{enumerate}

\section{Related Work}
\textbf{Judgment-based evaluators and self-assessment} This approach utilizes {explicit judgments} either from dedicated evaluators (judge LLMs, PRMs) or from the generator’s own self-assessment to score step correctness. Judge LLMs and PRMs characterize step-level correctness via verbal decisions or scalar rewards, but require substantial compute to sample full CoT or to train the evaluator \citep{ye2025cotentropy,zheng2023mtbench,gu2024llmasjudge}. Generator-driven variants prompt the LLM itself to verbalize its confidence through additional generations, avoiding a separate evaluator but still incur extra sampling and exhibit brittleness to prompting/calibration choices \citep{kadavath2022mostly}.

\textbf{Representation-driven signals} This approach derives correctness signals directly from a model’s internal representation. At the token level, uncertainty signals such as entropy and maximum softmax probability are computed from the predictive probabilities generated by LLMs; these signals can be aggregated into outcome-level signals and have been adapted to reasoning-centric settings \citep{guo2017calibration,xie2024ats,huang2025reppl}. At the outcome level, embeddings across tokens over the CoT are first aggregated into a single embedding; correctness signals are then derived either by extracting correlated features from this aggregate representation or by decomposing it spectrally or semantically to detect hallucinations \citep{chen2024inside,grewal2024semantic}. While they avoid the heavy generation/training of judgment-based approaches, these methods predominantly yield token-level or outcome-level signals and seldom align with the desired {step-level} granularity.

\section{Problem Setup}\label{sec:prob-setup}
Let $\pi$ be an $L$-layer causal LLM. Given a question $Q$, $\pi$ produces a reasoning trajectory
$S = [\,s_1, s_2, \dots, s_H]$, where $H$ is the number of reasoning steps and $s_j$ is the $j$-th step. We write $S_{1:j}$ for the prefix containing the first $j$ steps.

Let $\mathcal{D}=\{Q^{(1)},\dots,Q^{(n)}\}$ be a set of questions. For each $Q^{(i)}$, the model $\pi$ produces a trajectory $S^{(i)}=[s_{i,1},\dots,s_{i,H_i}]$ with step-level ground-truth labels $\hat Y^{(i)}=\{\hat y_{i,1},\dots,\hat y_{i,H_i} : \hat y_{i,j}\in\{0,1\}\}$ where $\hat y_{i,j}=1$ indicates the step $s_{i,j}$ is correct. These labels can be obtained from human annotators or estimated via additional rollouts from $\pi$ or external judge LLMs \citep{wang2024mathshepherdverifyreinforcellms}.

We introduce a scoring function $g:\ (Q^{(i)}, S^{(i)}_{1:j})\to\mathbb{R}$
which assigns a correctness score to step \(s_{i,j}\) given its prefix \((Q^{(i)}, S^{(i)}_{1:j})\); larger values indicate a higher likelihood that \(s_{i,j}\) is correct. Our goal in step-level correctness characterization is for \(g(Q^{(i)}, S^{(i)}_{1:j})\) to achieve high classification accuracy against the ground-truth \(\hat y_{i,j}\) for all steps \(j\in\{1,\dots,H_i\}\) across all trajectories \(\{S^{(1)},\dots,S^{(n)}\}\). For outcome-level, the objective is for \(g(Q^{(i)}, S^{(i)})\) (the score of the final step \(s_{i,H_i}\) in each trajectory \(S^{(i)}\)) to achieve high classification accuracy against the ground-truth across all questions in \(\mathcal{D}\).

\section{Methodology}

\subsection{Local Intrinsic Dimension (LID)}\label{sec:lid-desc}
Given a question $Q^{(i)}\in\mathcal{D}$, consider its $j$-th reasoning step $s_{i,j}$ and representation $E_{\pi,j}^{(i)} \in \mathbb{R}^D$ generated by $\pi$. Let $\{E_{\pi,j}^{(t)}\}_{t=1}^T$ denote the $T$ nearest neighbors of $E_{\pi,j}^{(i)}$, where each neighbor is the representation at the $j$-th reasoning step drawn from CoTs for other questions in the same dataset $\mathcal{D}$. The LID of $E_{\pi,j}^{(i)}$ is
\[
m_{\pi}\!\big(E_{\pi,j}^{(i)}\big)
\;=\;
\left(\frac{1}{T-1}\sum_{k=1}^{T-1}\frac{d_T}{d_k}\right)^{-1},
\]
where $d_k$ is the Euclidean distance from $E_{\pi,j}^{(i)}$ to its $k$-th nearest neighbor in $\{E_{\pi,j}^{(t)}\}_{t=1}^T$.

\citet{yin2024} introduce LID as an outcome-level correctness signal in short, single-turn QA, observing that representations of incorrect answers lie in more complicated distributions than correct ones. We adopt LID as a foundational primitive and hypothesize it is also informative for CoTs in mathematical reasoning: along a correct prefix, each step adds constraints (e.g., fix a method, simplify expressions) that {narrow} the remaining solution space, compressing the reachable representation states around the prefix and yielding {lower} LID; incorrect prefixes tend to introduce contradictions or irrelevant branches, {expanding} plausible continuations and producing {higher} LID.

\subsection{Measuring Step-level Correctness via Step LID Delta}
Directly using $m_{\pi}(E_{\pi,j})$ as a step-level signal can be misleading. In decoder-only Transformers \citep{vaswani2023attentionneed}, the representation for step $s_j$ is contextualized by the entire prefix $S_{1:j}$. Thus $E_{\pi,j}$ (and its LID) reflects both the current step $s_j$ and all preceding steps, confounding the contribution of $s_j$. To isolate a step’s {marginal} correctness, we compare the LID of the trajectory {before} and {after} adding $s_j$ and define the \textbf{Step LID Delta}: $\Delta m_{\pi}\big(E_{\pi,j}\big):= m_{\pi}\big(E_{\pi,j}\big)-m_{\pi}\big(E_{\pi,j-1}\big)$.

This difference quantifies {how much} $s_j$ changes the LID relative to its prefix. Small increments indicate a move toward a more structured manifold, suggesting $s_j$ improves correctness. Larg increments indicate the manifold becomes more heterogeneous, suggesting potential error in $s_j$.

\subsection{Utilizing Distinct Representation Geometry via a Prover Model}
\citet{setlur2024} finds that, in reinforcement learning, estimating step-level rewards with a prover policy different from the base policy can substantially improve the base policy's performance. They argue that the prover provides additional variance to discriminate the quality of the base policy's actions while remaining aligned with the task objective. Motivated by this advantage, we introduce a prover model $\mu$ to measure step-level correctness under a distinct representation geometry.

Concretely, let $\mu$ be the prover LLM, not necessarily equal to $\pi$. For each reasoning step $s_j$ generated by $\pi$, we feed the prefix $S_{1:j}$ to $\mu$ and extract the prover representation $E_{\mu,j}$ at the last token of $s_j$. We then define the \textbf{LID Embedding Delta} under the prover: $m_{\mu}\big(\Delta E_{\mu,j}\big):=m_{\mu}\big(E_{\mu,j}-E_{\mu,j-1}\big)$.

When computing $m_{\mu}(\Delta E_{\mu,j})$, the neighbor set is formed from the deltas of embeddings $\{\Delta E_{\mu,j}^{(t)}\}_{t=1}^{T}$ rather than the raw embeddings $\{E_{\mu,j}^{(t)}\}_{t=1}^{T}$. Both $\Delta m_{\pi}(E_{\pi,j})$ and $m_{\mu}(\Delta E_{\mu,j})$ aim to measure the genuine correctness of the current step from complementary perspectives. The former compares LID before and after adding $s_j$ in the base model geometry, while the latter computes the LID of the embedding change in the prover geometry, focusing on the new information injected by $s_j$. Computing $E_{\mu,j}$ requires only a single forward pass through $\mu$; no rollouts from $\mu$ are required.

\subsection{ProcessLID}
We propose \textsc{ProcessLID}, a simple additive combination of the Step LID Delta and the LID Embedding Delta:
\[
R\!\big(E_{\pi,j}\big)\;=\;\Delta m_{\pi}\!\big(E_{\pi,j}\big)\;+\;\alpha\, m_{\mu}\!\big(\Delta E_{\mu,j}\big), \alpha\in\mathbb{R}_{> 0}.
\]
where $\alpha$ is a hyperparameter. We hypothesize the prover term \(m_{\mu}(\Delta E_{\mu,j})\) enhances discriminative power by contributing a signal that is partly orthogonal to the base-model signal \(\Delta m_{\pi}(E_{\pi,j})\) while retaining sufficient variance to separate truthful from untruthful steps generated by $\pi$. The asymmetric formulation is also intentional: measuring the base model with a Step LID Delta and the prover with an LID Embedding Delta maximizes the amount of new information in the prover’s signal that is not captured by the base model, compared with symmetric alternatives that use both Step LID Deltas \(\big(\Delta m_{\pi}(E_{\pi,j})+\alpha\,\Delta m_{\mu}(E_{\mu,j})\big)\) or both Embedding Deltas \(\big(m_{\pi}(\Delta E_{\pi,j})+\alpha\,m_{\mu}(\Delta E_{\mu,j})\big)\).

\subsection{Aggregating ProcessLID Across Layers}\label{sec:layer-aggregation}
LLMs produce a representation at each layer for every token. Thus, for an L-layer LLM \(\pi\) and a reasoning step \(s_j\), we obtain \(L\) per-layer ProcessLID signals \(R(E_{\pi,j,1}),\dots,R(E_{\pi,j,L})\). Given that different layers have different discriminative power, prior work \citep{yin2024} selects a single layer via heuristics. We propose a more generalizable approach that aggregates signals over a subset of layers to account for the fact that multiple layers can carry strong signals. We obtain this subset \(\mathcal L^*\subseteq\{1,\dots,L\}\) by selecting the layers that perform best on a disjoint calibration set.

Subsequently, we convert each per-layer signal \(R(E_{\pi,j,l})\) into a layer-wise \(p\)-value \(p_{\pi,j,l}\) using the same calibration set, then aggregate over the selected layers with Fisher’s method \citep{fisher1970statistical}:
$T_{j} = -2\sum_{l\in \mathcal L^*}\ln\big(p_{\pi,j,l}\big).$

Larger \(T_j\) indicates the step \(s_j\) is more likely incorrect. Implementation details for \(p\)-value normalization and the procedure to obtain \(\mathcal L^*\) are provided in Appendix \ref{app:layer-agg}.

\section{Experiment}\label{section:experiment}
We compare ProcessLID to other methods with two tasks:
\begin{enumerate}[topsep=0pt,itemsep=0ex,partopsep=0ex,parsep=1ex,align=left, leftmargin=*]
    \item Offline correctness classification: we aim to verify if ProcessLID could help detect incorrect CoT reasoning steps. Concretely, given math problems and labeled solution steps, we score each step to assess how well the scores correlate with the labels at the step and outcome granularity.
    \item Inference-time interventions: we aim to evaluate how ProcessLID scores can be used as inference-time signals to guide LLM reasoning. Given a question, we generate multiple rollouts and use per-rollout scores as correctness signals for answer selection.
\end{enumerate}

\subsection{Offline Correctness Classification on Labeled CoT}\label{sec:step-output-level-exp}

\begin{table}[!htbp]
    \centering
    \resizebox{.80\linewidth}{!}{
        \begin{tabular}{l | cccc}
        \toprule
        \textbf{} & \textbf{GSM8K} & \textbf{MATH} &
        \textbf{OmniMath} & \textbf{OlympiadBench} \\
        \midrule
        $\#$ of Trajectories & 375 & 955 & 951 & 561 \\
        $\#$ of Steps & 1401 & 3969 & 4338 & 2731 \\ 
        $\%$ of Correct Steps & 85.51 & 85.59 & 83.52 & 84.55 \\
        \bottomrule
        \end{tabular}
    }
    \vspace{5pt}
    \caption{\label{tab:processbench-stats} Statistics of the sub-datasets of {ProcessBench}}
\end{table}

\textbf{Datasets} For step-level evaluation, we use \textbf{ProcessBench} \citep{zheng2025processbenchidentifyingprocesserrors}, which provides $\sim$3.4K reasoning trajectories with step-level labels from four math sources: GSM8K \citep{cobbe2021trainingverifierssolvemath}, MATH \citep{hendrycks2021measuringmathematicalproblemsolving}, OmniMath \citep{gao2024omnimathuniversalolympiadlevel}, and OlympiadBench \citep{he2024olympiadbenchchallengingbenchmarkpromoting}, listed in order of increasing difficulty from grade school to Olympiad level. We partition ProcessBench into {disjoint sub-datasets} by question source and report results separately to make the effect of task difficulty explicit. To remove duplicated questions, we discard $\sim$600 trajectories, leaving $\sim$2.8K trajectories. Table \ref{tab:processbench-stats} summarizes the resulting statistics.

For outcome-level evaluation, we sampled 5K problems from MATH and generated CoTs with step and outcome-level labels to curate \textbf{MATH-CoT-Labeled}; the final-answer accuracy is $77.98\%$.

\textbf{Models} We evaluate methods on six generator (base) models: Llama-3.1-8B-Instruct \citep{grattafiori2024llama3herdmodels} (abbrev. LLAMA-3.1-8B) and five DeepSeek-R1-Distill variants \citep{deepseekai2025deepseekr1incentivizingreasoningcapability}: DS-QW-1.5B, DS-QW-7B, DS-QW-14B, DS-QW-32B, and DS-LLAMA-8B. The DS-QW prefix models follows Qwen2.5 backbones \citep{qwen2025qwen25technicalreport}; DS-LLAMA-8B follows the Llama-3.1-8B backbone. For ProcessLID, We use DS-QW-14B as the prover for all base models.

\textbf{Evaluation Metrics} We report the Area Under the Receiver Operating Characteristic Curve (AUROC), which measures classification accuracy over various thresholds. 
\begin{enumerate}[topsep=0pt,itemsep=0ex,partopsep=0ex,parsep=1ex,align=left, leftmargin=*]
    \item Step level: Let \(j\) index a reasoning step and let \(\mathcal{I}_j\) be the set of trajectories that contain a \(j\)-th step. For each \(j\), we compute AUROC using scores \( \{ g(Q^{(i)}, S^{(i)}_{1:j}) : i \in \mathcal{I}_j \}\) and ground truths \(\{ \hat y_{i,j} : i \in \mathcal{I}_j \}\). We then average these per-step AUROC values over the set of {valid step indices} \(\mathcal{J}\):
    \[
    \mathrm{AUC}_{\text{step}}
    \;=\;
    \frac{1}{|\mathcal{J}|}
    \sum_{j \in \mathcal{J}}
    \text{AUROC }\!\Big(
    \{ g(Q^{(i)}, S^{(i)}_{1:j}) \}_{i \in \mathcal{I}_j},
    \{ \hat y_{i,j} \}_{i \in \mathcal{I}_j}
    \Big).
    \]
    To ensure stability, \(\mathcal{J}\) excludes step index with $<50$ instances or labels from only one class.

    \item Outcome level:  We compare $g(Q^{(i)}, S^{(i)})$ for the final step of every trajectory with its ground truth $\hat y_{i, H_i}$ to compute a single AUROC:
    \[
    \mathrm{AUC}_{\text{outcome}}
    \;=\;
    \text{AUROC }\!\big(
    \{ g(Q^{(i)}, S^{(i)}) \}_{i=1}^n,
    \{ \hat y_{i,H_i} \}_{i=1}^n
    \big).
    \]

\end{enumerate}

\textbf{ProcessLID Setup} When computing the LID of either the base model \(\pi\) or the prover model \(\mu\) for a reasoning step \(s_j\), we form the neighbor set from the \(j\)-th step of {all other} trajectories in the {same dataset} that contain a \(j\)-th step. We provide analysis on the choice of the neighborhood size in Appendix \ref{app:nn-analysis}. We choose the scalar weight \(\alpha\) using a disjoint calibration split: we sweep \(\alpha \in \{0.0, 0.2, 0.4, \ldots, 2.0\}\) and select the value that maximizes validation $\text{AUC}_{\text{step}}$. 

\textbf{Baselines} We consider five baselines. \emph{Random} assigns a score sampled from $\mathrm{Unif}(0,1)$. \emph{LN Entropy} \citep{malinin2021uncertaintyestimationautoregressivestructured} computes the length normalized entropy of a reasoning step by averaging token level entropies over the step (implementation in Appendix~\ref{app:ln-entropy}). \emph{CoT Entropy} \citep{ye2025uncertaintyawarestepwiseverificationgenerative} approximates the entropy of the binary distribution on the correctness of a step. The approximation is done by marginalizing over $N$ sampled CoT from a judge LLM on whether the step is correct. We use DS-QW-14B as the judge LLM and sample $N=10$ CoTs at high temperature per step. \emph{Chain of Embeddings (CoE)} \citep{wang2025latentspacechainofembeddingenables} averages over the embeddings of all tokens in a step at each layer of the LLM. An uncertainty score is computed based on the L2 norm difference and the angle between the aggregated embeddings at consecutive layers. \emph{Vanilla LID} \citep{yin2024} directly computes the LID of a reasoning step using the base model, i.e., $m_{\pi}(E_{\pi,j})$.

Because \emph{LN Entropy}, \emph{CoE}, \emph{Vanilla LID}, and ProcessLID only require representations from an LLM, when we "specify the generator model" we keep the input reasoning trajectories from the dataset {fixed} and vary only the LLM used to extract representations. This avoids the heavy computational cost of re-generating and re-labeling rollouts. In contrast, \emph{Random} and \emph{CoT Entropy} do not depend on the base model; therefore, they yield a single result across all base models per dataset.

\begin{table}[!htbp]
    \centering
    \resizebox{\linewidth}{!}{
        \begin{tabular}{l | cccccc | c}
        \toprule
        \textbf{Method / Model} & \textbf{LLAMA-3.1-8B} & \textbf{DS-QW-1.5B} &
        \textbf{DS-QW-7B} & \textbf{DS-LLAMA-8B} &
        \textbf{DS-QW-14B} & \textbf{DS-QW-32B} &
        \textbf{\textit{Average}} \\
        
        \midrule
        \multicolumn{8}{c}{{ProcessBench GSM8K (Step-level)}}\\
        \midrule
        Random & - & - & - & - & - & - & 49.90 \\
        CoT Entropy & - & - & - & - & - & - & 88.83 \\
        LN Entropy & 70.49 & 72.64 & 75.30 & 70.72 & 75.70 & 71.87 & 72.79 \\ 
        Chain of Embeddings & 58.76 & 69.98 & 73.49 & 67.85 & 64.54 & 74.14 & 68.12 \\
        Vanilla LID & 82.15 & 77.56 & 81.30 & 74.12 & 83.55 & 78.59 & 79.55 \\
        ProcessLID (Ours) & \textbf{90.88} & \textbf{89.95} & \textbf{89.22} & \textbf{90.08} & \textbf{92.22} & \textbf{91.09} & \textbf{90.57} \\

        \midrule
        \multicolumn{8}{c}{{ProcessBench MATH (Step-level)}} \\
        \midrule
        Random & - & - & - & - & - & - & 49.50 \\
        CoT Entropy & - & - & - & - & - & - & 83.31 \\
        LN Entropy & 71.17 & 75.33 & 74.69 & 73.19 & 75.90 & 74.67 & 74.16 \\ 
        Chain of Embeddings & 58.86 & 73.82 & 76.86 & 76.45 & 73.31 & 80.65 & 73.33 \\
        Vanilla LID & 83.16 & 77.72 & 82.87 & 76.66 & 82.07 & 80.48 & 80.49 \\
        ProcessLID (Ours) & \textbf{88.60} & \textbf{88.80} & \textbf{90.20} & \textbf{87.02} & \textbf{92.12} & \textbf{91.68} & \textbf{89.73} \\

        \midrule
        \multicolumn{8}{c}{{ProcessBench OmniMath (Step-level)}} \\
        \midrule
        Random & - & - & - & - & - & - & 51.29 \\
        CoT Entropy & - & - & - & - & - & - & 81.76 \\
        LN Entropy & 65.90 & 70.49 & 69.67 & 69.07 & 70.71 & 70.52 & 69.44 \\
        Chain of Embeddings & 59.63 & 70.07 & 71.79 & 75.82 & 71.74 & 75.87 & 70.82 \\
        Vanilla LID & 83.14 & 78.69 & 82.93 & 77.91 & 80.52 & 80.84 & 80.67 \\
        ProcessLID (Ours) & \textbf{88.35} & \textbf{88.04} & \textbf{88.72} & \textbf{85.79} & \textbf{90.21} & \textbf{90.33} & \textbf{88.57} \\

        \midrule
        \multicolumn{8}{c}{{ProcessBench OlympiadBench (Step-level)}} \\
        \midrule
        Random & - & - & - & - & - & - & 50.36 \\
        CoT Entropy & - & - & - & - & - & - & 77.78 \\
        LN Entropy & 66.64 & 71.51 & 71.19 & 69.54 & 72.90 & 72.57 & 70.73 \\
        Chain of Embeddings & 66.03 & 71.42 & 75.10 & 76.45 & 73.31 & 78.65 & 73.50 \\
        Vanilla LID & 79.97 & 75.44 & 77.67 & 72.20 & 75.14 & 74.86 & 75.88 \\
        ProcessLID (Ours) & \textbf{86.70} & \textbf{87.77} & \textbf{89.36} & \textbf{85.57} & \textbf{90.78} & \textbf{88.78} & \textbf{88.16} \\

        \midrule
        \multicolumn{8}{c}{{MATH-CoT-Labeled (Outcome-level)}} \\
        \midrule
        Random & - & - & - & - & - & - & 49.24 \\
        CoT Entropy & - & - & - & - & - & - & 69.01 \\
        LN Entropy & 64.42 & 62.49 & 62.16 & 63.34 & 62.71 & 62.54 & 63.03 \\ 
        Chain of Embeddings & 60.15 & 57.50 & 60.40 & 60.84 & 56.64 & 58.78 & 59.05 \\
        Vanilla LID & 69.41 & 67.66 & 70.45 & 68.55 & 68.70 & 66.67 & 68.57 \\
        ProcessLID (Ours) & \textbf{78.06} & \textbf{77.30} & \textbf{80.85} & \textbf{78.39} & \textbf{78.50} & \textbf{79.91} & \textbf{78.84}\\
        \bottomrule
        \end{tabular}
    }
    \vspace{5pt}
    \caption{\label{tab:step-outcome-level-main-results} Main results of step-level and outcome-level correctness characterization over four sub-datasets of ProcessBench. Best results are in \textbf{bold}.}
\end{table}

Tables \ref{tab:step-outcome-level-main-results} summarize the benchmarks. Overall, ProcessLID is consistently the top performer across models and datasets, exceeding the strongest baselines by $7.33$ AUROC at the step level and $9.83$ AUROC at the outcome level. In addition, it delivers material gains over Vanilla LID, with a margin of $10.11$ AUROC at the step level and $10.27$ AUROC at the outcome level. These gains indicate that our innovations strengthen LID’s discriminative power beyond its vanilla formulation.

\textbf{Robustness to task difficulty} As difficulty increases from grade school (GSM8K) to Olympiad (OlympiadBench) level, ProcessLID’s step level AUROC varies by less than $2.41$, indicating robustness across task difficulties. In contrast, CoT Entropy degrades monotonically from $88.83$ to $77.78$. This pattern reflects a fundamental limitation of external judgment methods: their performance is bounded by the external model’s capability. Once task difficulty exceeds the external model's capability, the resulting reward is no longer reliable. In contrast, ProcessLID does not depend on inference time judgments from an external model, it provides a more stable internal reward when task difficulty varies widely.

\textbf{Robustness across base models} Within each dataset, ProcessLID varies by less than $5.31$ AUROC across base models, suggesting minimal reliance on model-specific representation geometries. By comparison, CoE exhibits sharp drops ($5.78$–$14.45$ AUROC) on LLAMA-3.1-8B across all datasets. CoE relies on magnitude and angle features, assuming that correctness correlates with small angles and large magnitudes; such assumptions may not transfer across model architectures or training regimes. In contrast, ProcessLID computes LID from statistics that compare each step’s representation relative to its neighborhood representations within the same base model, making no assumption about an absolute representation geometry.

Appendix \ref{app:step-level-pool-auroc} reports the step-level AUROC computed by combining correctness signals from {all} steps and evaluating one AUROC (i.e., without first computing AUROC per step and then averaging). This result yields the same ranking and comparable margins.

\subsection{Inference-Time Intervention for Answer Selection}

\textbf{Experiment setup} Let \(\mathcal D=\{Q^{(1)},\dots,Q^{(M)}\}\) be the questions with ground truth answers \(\mathcal A=\{A^{(1)},\dots,A^{(M)}\}\). For each \(Q^{(i)}\), we sample \(N\) CoT trajectories \(S^{(i,1)},\dots,S^{(i,N)}\) from the generator model with answers \(\hat A^{(i,1)},\dots,\hat A^{(i,N)}\). For each rollout \(S^{(i,n)}\), we assign \(g(Q^{(i)}, S^{(i,n)})\) as the rollout’s correctness signal, i.e., scores assigned by ProcessLID or other baselines. We set \(N=10\) and report results averaged over three independent trials with different random seeds.

\textbf{Datasets and Models} We use LLAMA-3.1-8B and DS-LLAMA-8B as our generator model $\pi$. We randomly sample 150 questions from the dataset \textbf{MATH-500} \citep{lightman2023letsverifystepstep}.

\textbf{ProcessLID setup} We segment each rollout into semantically self-contained steps by splitting on double-newline delimiters (\texttt{\textbackslash n\textbackslash n}) and take the final step’s score \(R(E_{\pi,H})\) as the rollout signal. Because $R(E_{\pi,j})$ depend on \(m_{\pi}(E_{\pi,j-1})\) and \(E_{\mu,j-1}\) from the previous step $s_{j-1}$, we compute scores sequentially for all steps \(j=1,\dots,H\).

\textbf{Baselines} We consider four baselines. \emph{Random} assigns each rollout a score sampled from $\text{Unif}(0,1)$. \emph{LN Entropy} computes the same length-normalized entropy described in Section \ref{sec:step-output-level-exp} for each rollout. \emph{Vanilla LID} computes the same LID described in Section \ref{sec:step-output-level-exp} and follows the same setup as ProcessLID described in the previous section. \emph{Reward Model} is a sequence scorer that assigns higher values to responses better aligned with a given prompt; we use Skywork-Reward-V2-Llama-3.1-8B \citep{liu2025skyworkrewardv2scalingpreferencedata}, a LLAMA-3.1-8B model with a scalar head fine-tuned on preference data. It is ranked first on RewardBench V2 \citep{malik2025rewardbench2advancingreward}, a comprehensive benchmark evaluating reward models' alignment with human preferences. Because this model is a high-capacity generative backbone explicitly trained to score sequences, it serves as a strong upper-bound across evaluation metrics.

\begin{table}[!htbp]
    \centering
    \resizebox{.85\linewidth}{!}{
        \begin{tabular}{l | cc | c}
        \toprule
        \textbf{Method / Model} & \textbf{LLAMA-3.1-8B} & \textbf{DS-LLAMA-8B} & \textbf{\textit{Average}} \\
        
        \midrule
        \multicolumn{4}{c}{{Oracle @ N Pruned 5}}\\
        \midrule
        \rowcolor{gray!20}Reward Model & ${\underline{75.56_{2.33}}}$ & $\underline{82.44_{1.28}}$ & $\underline{79.00}$ \\
        Random & $71.78_{1.58}$ & $79.44_{1.31}$ & 75.61\\
        LN Entropy & $71.11_{1.55}$ & $79.11_{2.16}$ & 75.11\\
        Vanilla LID & $75.33_{1.07}$ & $79.33_{4.65}$ & 77.33 \\
        ProcessLID (Ours) & $\mathbf{78.00_{3.20}}$ & $\mathbf{84.00_{1.85}}$ & $\mathbf{81.00}$ \\

        \midrule
        \multicolumn{4}{c}{{Weighted Majority Vote}}\\
        \midrule
        \rowcolor{gray!20} Reward Model & ${63.56_{2.85}}$ & $\mathbf{80.44_{0.71}}$ & ${72.00}$ \\
        Random & $62.00_{1.26}$ & $79.22_{1.17}$ & 70.61\\
        LN Entropy & ${62.89_{0.36}}$ & $78.89_{0.94}$ & 70.89\\
        Vanilla LID & $\underline{64.67_{2.82}}$ & $78.67_{2.82}$ & 71.67 \\
        ProcessLID (Ours) & $\mathbf{65.33_{3.20}}$ & $\underline{79.33_{1.85}}$ & $\mathbf{72.33}$ \\
        
        \midrule
        \multicolumn{4}{c}{{Best of N}}\\
        \midrule
        \rowcolor{gray!20} Reward Model & $\mathbf{59.11_{1.42}}$ & $\mathbf{76.44_{1.78}}$ & $\mathbf{67.78}$ \\
        Random & $49.16_{0.62}$ & $63.18_{0.29}$ & 56.17\\
        LN Entropy & $46.00_{3.26}$ & $64.44_{2.33}$ & 55.22\\
        Vanilla LID & $56.67_{3.24}$ & $65.33_{3.85}$ & 61.00 \\
        ProcessLID (Ours) & $\underline{57.33_{2.13}}$ & $\underline{74.59_{2.97}}$ & $\underline{65.96}$ \\
        \bottomrule
        \end{tabular}
    }
    \vspace{1pt}
    \caption{\label{tab:rollout-results}Main results of rollout. The presented accuracies are averaged over three independent trials. Subscript values represent the $95\%$ confidence interval of the mean accuracy. Best results are in \textbf{bold}. Second-to-best results are in \underline{underline}}
\end{table}

\textbf{Evaluation metric}
We consider three accuracy metrics. 


\begin{enumerate}[topsep=0pt,itemsep=0ex,partopsep=0ex,parsep=1ex,align=left,leftmargin=*]
  \item {Oracle@N (Pruned-5):} remove the five candidates with the smallest \(g(Q^{(i)}, S^{(i,n)})\). We consider the model correct if any of the remaining \(N-5\) candidates is correct.

  \item {Best-of-N (BoN):} select \(\hat A^{(i,*)}=\arg\max_{n} g(Q^{(i)}, S^{(i,n)})\). We consider the model correct iff \(\hat A^{(i,*)}\) is correct.

  \item {Weighted Majority Vote:} assign to each candidate $\hat A^{(i,n)}$ a weight equal to the Softmax-normalized value of \(g(Q^{(i)}, S^{(i,n)})\) with temperature \(\tau=5\). Perform a weighted majority vote over candidates. We consider the model correct if the selected candidate is correct.
\end{enumerate}

Table~\ref{tab:rollout-results} presents the results. On \emph{Oracle@N (Pruned-5)} and \emph{Weighted Majority Vote}, our method outperforms the reward model for both generator models by an average of 2.00 and 0.33 AUROC. For \emph{Best of N}, our method trails the reward model by only 1.82 AUROC on average. Surpassing the reward model on two metrics and remaining highly competitive on \emph{Best of N}—all without any additional training or task-specific supervision—underscores the practicality of ProcessLID.

We also highlight that our method outperforms Vanilla LID on all three metrics by average margins of 3.67, 0.66, and 4.96 AUROC. This demonstrates a substantial improvement of ProcessLID over its vanilla counterpart.

\section{Analysis}
\subsection{Component Ablation}\label{sec:component-ablation}

\begin{table}[!htbp]
    \centering
    \resizebox{\linewidth}{!}{
        \begin{tabular}{l | cccccc | c}
        \toprule
        \textbf{Method / Model} & \textbf{LLAMA-3.1-8B} & \textbf{DS-QW-1.5B} &
        \textbf{DS-QW-7B} & \textbf{DS-LLAMA-8B} &
        \textbf{DS-QW-14B} & \textbf{DS-QW-32B} &
        \textbf{\textit{Average}} \\
        
        \midrule
        \multicolumn{8}{c}{{ProcessBench GSM8K}}\\
        \midrule
        ProcessLID (Original) & 90.88 & 89.95 & 89.22 & 90.08 &\textbf{ 92.22} & 91.09 & 90.57 \\
        w/o Aggregation & 89.72 & 89.41 & 88.41 & 88.58 & 90.51 & 89.55 & 89.36 ($-1.21$) \\
        Reversed & 88.43 & 88.24 & 86.99 & 87.34 & 89.61 & 88.72 & 88.22 ($-2.35$)\\
        Only Prover & 87.25 & 86.10 & 86.10 & 87.25 & 88.41 & 88.41 & 87.25 ($-3.20$) \\
        Vanilla w/ Prover & \textbf{91.43} & \textbf{91.33} & \textbf{90.96} & \textbf{91.87} & 91.91 & \textbf{91.60} & \textbf{91.52} ($\mathbf{+1.03}$)\\ 
        
        \midrule
        \multicolumn{8}{c}{{ProcessBench MATH}}\\
        \midrule
        ProcessLID (Original) & \textbf{88.60} &\textbf{ 88.80} & \textbf{90.20} & \textbf{87.02} & \textbf{92.12} &\textbf{ 91.68} & \textbf{89.73} \\
        w/o Aggregation & 86.92 & 88.04 & 88.52 & 86.68 & 90.13 & 90.23 & 88.42 ($-1.31$)\\
        Reversed & 85.12 & 86.44 & 87.29 & 85.09 & 89.58 & 89.08 & 87.10 ($-2.63$)\\
        Only Prover & 86.83 & 86.96 & 86.96 & 86.83 & 87.42 & 87.42 & 87.07 ($-2.66)$ \\
        Vanilla w/ Prover & 87.71 & 86.90 & 87.95 & 85.28 & 86.08 & 88.01 & 86.99 ($-2.74$)\\ 
        
        \midrule
        \multicolumn{8}{c}{{ProcessBench OmniMath}}\\
        \midrule
        ProcessLID (Original) & \textbf{88.35} & \textbf{88.04} & \textbf{88.72} & \textbf{85.79} & \textbf{90.21} & \textbf{90.33} & \textbf{88.57} \\
        w/o Aggregation & 87.61 & 86.81 & 86.73 & 85.09 & 89.28 & 88.80 & 87.39 ($-1.18$)\\
        Reversed & 85.12 & 86.44 & 87.29 & 85.09 & 89.68 & 89.08 & 87.12 ($-1.45$)\\
        Only Prover & 83.34 & 84.35 & 84.35 & 83.84 & 86.66 & 86.66 & 84.87 ($-3.70$) \\
        Vanilla w/ Prover & 85.03 & 83.43 & 84.84 & 81.35 & 79.10 & 84.70 & 83.08 ($-5.49$)\\         
        
        \midrule
        \multicolumn{8}{c}{{ProcessBench OlympiadBench}}\\
        \midrule
        ProcessLID (Original) & 86.70 & \textbf{87.77} & \textbf{89.36} & \textbf{85.57} & \textbf{90.78} & \textbf{88.78} & \textbf{88.16} \\
        w/o Aggregation & \textbf{87.27} & 87.52 & 88.28 & 84.23 & 90.62 & 88.46 & 87.73 ($-0.43$)\\
        Reversed & 85.80 & 85.26 & 86.55 & 81.77 & 90.17 & 86.67 & 86.04 ($-2.12$)\\
        Only Prover & 86.83 & 86.49 & 86.49 & 86.83 & 87.92 & 87.92 & 87.08 ($-1.08$)\\
        Vanilla w/ Prover & 85.73 & 81.80 & 84.37 & 81.54 & 79.59 & 83.87 & 82.82 ($-5.34$)\\ 
        \bottomrule
        \end{tabular}
    }
    \vspace{5pt}
    \caption{\label{tab:comp-ablation} Component ablation results over four sub-datasets of ProcessBench. Value in parentheses under the \textbf{\textit{Average}} column indicates the performance difference with ProcessLID. Best results are in \textbf{bold}} 
\end{table}

Our \textbf{ProcessLID} has three essential components: (i) a prover model $\mu$ that evaluates LID under a distinct representation geometry, (ii) two asymmetric delta signals (Step LID Delta and LID Embedding Delta) that isolate the correctness of a single step, and (iii) aggregation across layers of the LLM that captures strong signals from multiple layers. We ablate each component under the same experimental setup as in Section~\ref{sec:step-output-level-exp} by evaluating the following variants:
\begin{enumerate}
[topsep=0pt,itemsep=0ex,partopsep=0ex,parsep=1ex,align=left, leftmargin=*]
    \item \emph{w/o Aggregation} replaces Fisher's aggregation over $\mathcal L^*$ with a single best layer;
    \item \emph{Vanilla w/ Prover} computes vanilla LID for both base and prover terms:
    $R(E_{\pi,j}) = m_{\pi}(E_{\pi,j}) + \alpha m_{\mu}(E_{\mu,j})$;
    \item \emph{Only Prover} uses only the prover term:
    $R(E_{\pi,j}) = m_{\mu}(\Delta E_{\mu,j})$;
    \item \emph{Reversed} swaps the roles of base and prover:
    $R(E_{\pi,j}) = \Delta m_{\mu}(E_{\mu,j}) + \alpha m_{\pi}(\Delta E_{\pi,j})$.
\end{enumerate}
Table~\ref{tab:comp-ablation} summarizes the results. In 19 out of 24 settings, ProcessLID outperforms all ablated variants; in the remaining cases, the gap is small ($<1.8$ AUROC), suggesting there is no systematic setting in which a simpler variant is clearly preferable.

\begin{figure}[!htbp]

  \centering
  \includegraphics[width=.70\linewidth]{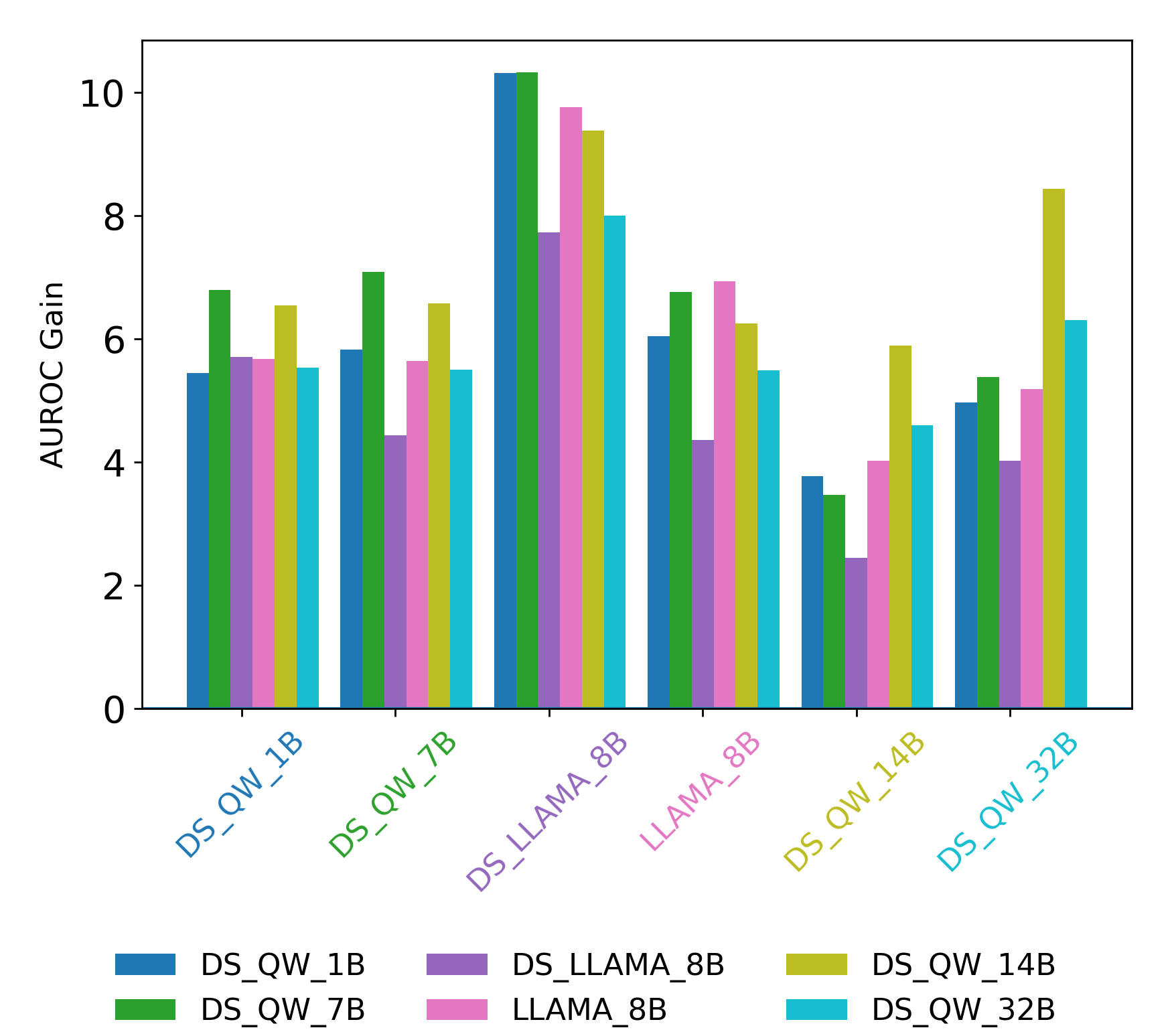} 
  \caption{\label{fig:model-ablation} AUROC improvement from adding a prover $\mu$, relative to the \textit{w/o Prover} variant. Bars are grouped by base model $\pi$ (x-axis). Within each base model, bars correspond to candidate provers (legend), ordered by increasing parameter size.}
\end{figure}

The \emph{Reversed} variant exhibits an average drop of 2.13 AUROC, underscoring that ProcessLID’s specific asymmetric formulation is not arbitrary: letting the base model contribute the Step LID Delta and the prover contribute the LID Embedding Delta yields noticeably stronger signals than swapping their roles (see also Section~\ref{sec:asym-formulation} for a deeper analysis).

Moreover, the \emph{Vanilla w/ Prover} variant (average drop 3.14 AUROC) and the \emph{Only Prover} variant (average drop 2.66 AUROC) show that our gains are not simply due to adding a stronger prover model. \emph{Vanilla w/ Prover} has access to exactly the same base and prover representations as ProcessLID, but lacks the delta-based design and layer-wise aggregation; its weaker performance indicates that the prover model's raw representation power alone is insufficient. Likewise, \emph{Only Prover} demonstrates that the prover signal by itself cannot match ProcessLID, highlighting the importance of the asymmetric synergy between the base model’s Step LID Delta $\Delta m_{\pi}(E_{\pi,j})$ and the prover’s LID Embedding Delta $m_{\mu}(\Delta E_{\mu,j})$.

Overall, these ablations indicate that all three ingredients of ProcessLID—the prover’s distinct representation geometry, the asymmetric formulation, and aggregating signals across layers—each contribute substantially to the final performance, and that the improvement over vanilla LID is not dominated by merely using a stronger prover.

\subsection{Prover Model Ablation}\label{sec:model-ablation}

We analyze how the choice of prover \(\mu\) affects ProcessLID. For each base model \(\pi\) described in Section \ref{sec:step-output-level-exp}, we set its prover $\mu$ to every other base models, compute the step-level AUROC of \(R(E_{\pi,j})\), and report the gain over the \textit{w/o Prover} variant (Section \ref{sec:component-ablation}). This isolates the contribution of the prover itself.

Figure \ref{fig:model-ablation} shows results averaged across the four ProcessBench subsets; per-subset results are provided in Appendix~\ref{app:model-ablation}. We observe a consistent non-monotonic pattern: gains do not scale with prover size. For all base models, the performance gain first increases as \(\mu\) scales, achieves the best performance gain for a prover that is moderately weaker or stronger than \(\pi\) (e.g., DS–QW–14B in many cases), and then declines for the larger provers. This contrasts with external-judgment approaches (judge LLMs or PRMs), where the reward reliability typically scales with the external model’s size.

\subsection{Analysis on the Effectiveness of Prover Models}\label{sec:align-sep}

\begin{figure}[!htbp]

  \centering
   \includegraphics[width=.49\linewidth]{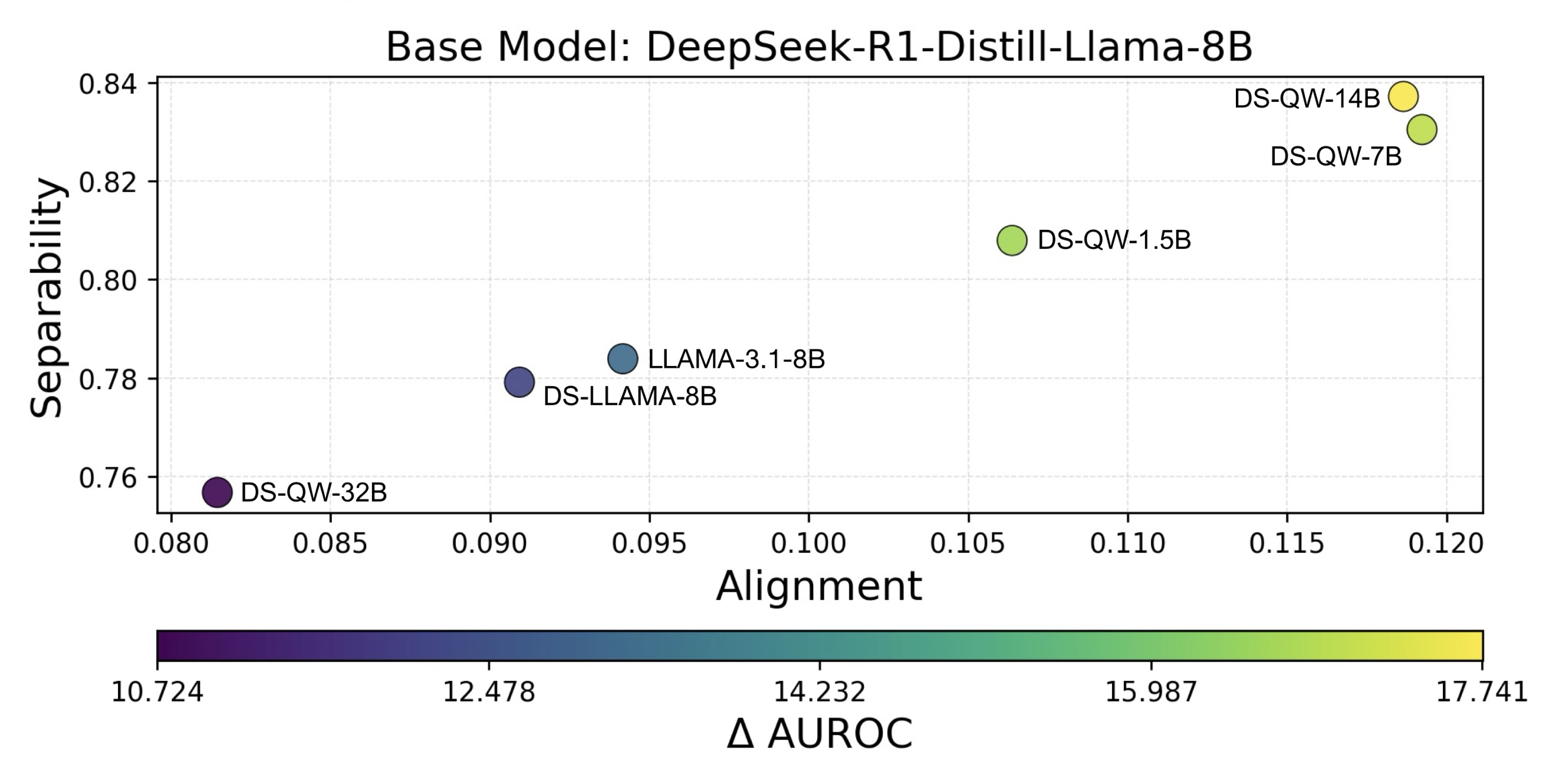}\hfill
  \includegraphics[width=.49\linewidth]{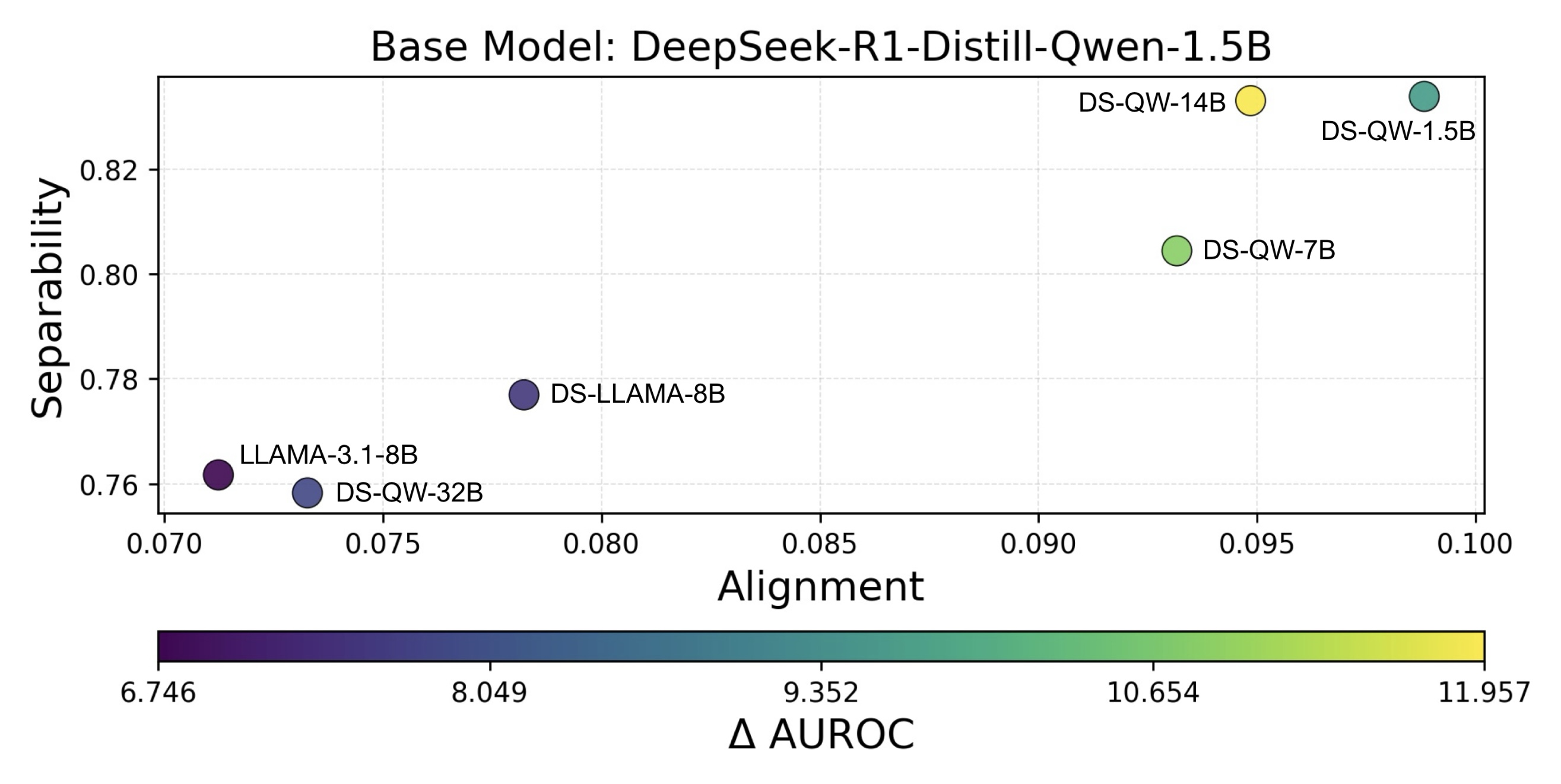}
  \caption{\label{fig:align-sep} AUROC gain for candidate prover models $\mu$ as a function of Alignment (x-axis) and Separability (y-axis), with the base model fixed. Each point is labeled by $\mu$; point color indicates the AUROC gain contributed by that prover. The color bar maps from color to the numeric AUROC gain (darker = smaller, brighter = larger).}
\end{figure}

Motivated by the non-monotonic relationship between prover size and performance gains observed in Section \ref{sec:model-ablation}, we ask {how} and {why} a prover helps. We hypothesize the prover's effectiveness is governed by two axes: (i) {Alignment}—how much correctness information in the prover’s signal is not captured by the base signal; and (ii) {Separability}—the prover signal’s own discriminative power.

\textbf{Alignment} We define Alignment as the mutual information \(I(\mathbf{r}; \hat{\mathbf{Y}})\) between the residual \(\mathbf{r}\) and the ground-truth step labels \(\hat{\mathbf{Y}}\). Here, \(\mathbf{r}\) is the prover signal's “new” information not captured by the base model. We obtain \(\mathbf{r}\) by removing from the prover’s signal whatever can be explained by the base model’s signal via kernel regression. Larger values of \(I(\mathbf{r}; \hat{\mathbf{Y}})\) indicate that the prover contributes more label-relevant (correctness-relevant) information beyond the base model. See Appendix \ref{app:align-sep-details} for a formal construction and validation.

\textbf{Separability} We measure Separability as the step-level AUROC (Section \ref{sec:step-output-level-exp}) when scoring steps {only} with the prover’s signal \(m_\mu(\Delta E_{\mu,j})\).

For each base model \(\pi\) (described in Section \ref{sec:step-output-level-exp}), we set its prover $\mu$ to every other base model and evaluate on ProcessBench using the step-level experiment setup in Section \ref{sec:step-output-level-exp}. For each $(\pi, \mu)$ pair, we report the AUROC improvement obtained by using ProcessLID as the correctness signal relative to using the base signal alone ($m_\pi(E_{\pi,j})$); this isolates the performance gain attributable to the prover.

Figure \ref{fig:align-sep} shows a clear trend: as both Separability and Alignment increase, the AUROC gain from the prover also increases. The same pattern holds for other base models (Appendix \ref{app:align-sep-results}). This explains the non-monotonic trend in Section~\ref{sec:model-ablation}: the largest prover (e.g., DeepSeek–Qwen–32B) often exhibits lower Separability and Alignment, suggesting larger size does not guarantee complementary, label-relevant correctness information. In short, effective prover selection should prioritize models that jointly maximize Separability and Alignment rather than raw size.

\subsection{Analysis on the Asymmetric Formulation of ProcessLID}\label{sec:asym-formulation}

\begin{table}[!htbp]
    \centering
    \resizebox{\linewidth}{!}{
        \begin{tabular}{l | cccccc | c}
        \toprule
        \textbf{Formulation / Model} & \textbf{LLAMA-3.1-8B} & \textbf{DS-QW-1.5B} &
        \textbf{DS-QW-7B} & \textbf{DS-LLAMA-8B} &
        \textbf{DS-QW-14B} & \textbf{DS-QW-32B} &
        \textbf{\textit{Average}} \\
        \midrule
        \multicolumn{8}{c}{{ProcessBench (Alignment $\uparrow$ / AUROC $\uparrow$)}}\\
        \midrule
        Both Step LID Delta & 0.077 / 86.94 & 0.067 / 82.14 & 0.069 / 82.77 &  0.079 / 79.64 &  0.091 / 80.11 &  0.074 / 83.95 &  0.076 / 82.59\\
        Both LID Embedding Delta &  \textbf{0.099} / 85.97 & 0.073 / 86.03 &  0.068 / 86.70 &  0.095 / 84.37 & \textbf{0.11} / 85.81 & 0.10 / 86.03 & 0.092 / 85.82 \\
        ProcessLID (Original) & 0.078 / \textbf{89.41} & \textbf{0.095} / \textbf{87.03} & \textbf{0.095} / \textbf{87.73} & \textbf{0.12} / \textbf{85.36} & 0.10 / \textbf{89.74}& \textbf{0.10} / \textbf{89.46} & \textbf{0.10} / \textbf{88.12} \\ 
        \bottomrule
        \end{tabular}
    }
    \vspace{5pt}
    \caption{\label{tab:asym-auroc-res-sep} Alignment and AUROC results for ProcessLID and its symmetric variants, evaluated over {ProcessBench}. Best results are in \textbf{bold}.}
\end{table}

Section~\ref{sec:align-sep} shows that a prover helps the most when it has high alignment and separability. We argue the asymmetric design $R_j=\Delta m_{\pi}(E_{\pi,j})+\alpha m_{\mu}(\Delta E_{\mu,j})$
is meant to exploit this: the base model contributes a Step LID Delta, while the prover contributes the LID of its embedding displacement. This pairing reduces redundancy between signals and preserves the prover’s complementary discriminative power.

We compare ProcessLID's formulation to two symmetric alternatives:
\textit{Both Step LID Delta} \(\;\Delta m_{\pi}(E_{\pi,j})+\alpha\,\Delta m_{\mu}(E_{\mu,j})\),
and \textit{Both LID Embedding Delta} \(\;m_{\pi}(\Delta E_{\pi,j})+\alpha\, m_{\mu}(\Delta E_{\mu,j})\) using the step-level experiment setup described in Section \ref{sec:step-output-level-exp}. Table \ref{tab:asym-auroc-res-sep} reports, for each base model evaluated on ProcessBench, the step-level performance and Alignment \(I(\mathbf{r};\hat{\mathbf{Y}})\).

Across nearly all base models, the asymmetric ProcessLID achieves the highest Alignment and the best AUROC, followed by \textit{Both LID Embedding Delta}, then \textit{Both Step LID Delta}. These results suggest that combining a base-model Step LID Delta with a prover LID Embedding Delta maximizes the prover’s unique, correctness-relevant contribution, yielding the strongest performance.

\section{Conclusion}
In this paper, we proposed a training-free, step-level internal reward signal. Our method achieves state-of-the-art performance across four datasets and six models, and remains competitive under inference-time scenarios. Ablation and alignment–separability analyses validated each component of ProcessLID and revealed why the prover model and asymmetric formulation are especially effective.

\bibliography{references}
\bibliographystyle{plainnat}

\clearpage
\appendix
\section{Appendix}

\subsection{Usage of LLMs}
We used an LLM (ChatGPT) solely to assist with copy-editing this manuscript (correcting typos, improving grammar, and rephrasing sentences for clarity and fluency). The LLM did not contribute to research ideation, problem formulation, experimental design, data collection, implementation, analysis, or interpretation of results; all technical content and decisions were made by the authors.

\subsection{Aggregating \texorpdfstring{ProcessLID}{ProcessLID} across layers}\label{app:layer-agg}

\textbf{Setup and notation}
For each step index $j$ and layer $l\in\{1,\dots,L\}$, let $R(E_{\pi,j,l})$ denote the
ProcessLID score evaluated at the last token of step $s_j$ using the
representation from layer $l$ (as defined in the main text). For calibration, we
assume a disjoint set
\[
\mathcal{C}_{l,j} \;=\; \big\{\big(R(E_{\pi,j,l}^{(m)}),\,\hat y_{j}^{(m)}\big)\big\}_{m=1}^{M},
\]
available for each $(l,j)$, where $\hat y_{j}^{(m)}\in\{0,1\}$ is the step-level
ground-truth label ($1=$ correct).

\textbf{P-value normalization}
We cast layer-wise scoring as a one-sided test “is this step incorrect?” against
the null “this step looks like a correct one.” Formally, let $F^{+}_{l,j}$ be the
empirical distribution of $R(\cdot)$ over \emph{correct} steps in the calibration set at
layer $l$, step $j$, we define the null hypothesis 
$$H_{0,l,j}:\; R(E_{\pi,j,l}) \text{ is typical of correct steps (drawn from }F^{+}_{l,j})$$
and the alternative hypothesis
$$H_{1,l,j}:\; R(E_{\pi,j,l}) \text{ is larger than typical (evidence of incorrectness)}$$
With the convention that larger $R$ indicates stronger evidence of incorrectness,
we compute an upper-tail $p$-value:
\[
p_{\pi,j,l}^{(i)}
\;=\;
\mathbb{P}_{T\sim F^{+}_{l,j}}\!\big[T \ge R(E_{\pi,j,l}^{(i)})\big]
\;\approx\;
\frac{1}{|\mathcal C^{+}_{l,j}|}
\sum_{(R',\,\hat y')\in \mathcal C^{+}_{l,j}}
\mathbf{1}\!\left[R' \ge R(E_{\pi,j,l}^{(i)})\right]
\]
where $\mathcal C^{+}_{l,j}=\{(R',\hat y')\in \mathcal C_{l,j}:\hat y'=1\}$.

\textbf{Selecting a subset of layers $\mathcal L^*$ (greedy selection on calibration)}
Aggregating \emph{all} layers empirically under-performs a single best layer because layers differ in how informative
their correctness signals are. We therefore select a subset $\mathcal L^*\subseteq\{1,\dots,L\}$
on the calibration split:

\begin{enumerate}[topsep=0pt,itemsep=0ex,partopsep=0ex,parsep=1ex,leftmargin=*]
  \item \textit{Rank layers by individual quality.}
  For each layer $l$, compute AUROC on $\mathcal C_{l,j}$ using $R(E_{\pi,j,l})$
  as the correctness signal, then rank layers $l_{1},\dots,l_{L}$ by decreasing AUROC.
  \item \textit{Evaluate top-$k$ aggregates.}
  For $k=1,\dots,L$:
  \begin{enumerate}\itemsep2pt
    \item First convert each per-layer score to a $p$-value using the
    procedure above, obtaining $\{p^{(m)}_{\pi,j,l}\}$ for all layers.
    \item For every calibration example $(m,j)$, aggregate the $p$-values from the
    top-$k$ layers via Fisher’s method:
    \[
    T^{(m)}_{j}(k) \;=\; -2\sum_{r=1}^{k}\ln\!\big(p^{(m)}_{\pi,j,l_{r}}\big).
    \]
    \item Compute AUROC of $T^{(m)}_{j}(k)$ against the labels $\hat y^{(m)}_{j}$.
  \end{enumerate}
  \item \textit{Choose the subset.}
  Let $k^{*}=\arg\max_{k}\mathrm{AUROC}(T(\cdot;k))$ (breaking ties by the smallest $k$),
  and set $\mathcal L^{*}=\{l_{1},\dots,l_{k^{*}}\}$.
\end{enumerate}

\noindent
At test time, we convert per-layer scores to $p$-values as above and report the
Fisher aggregate
\[
T_{j} \;=\; -2\sum_{l\in \mathcal L^*}\ln\!\big(p_{\pi,j,l}\big).
\]
Larger $T_{j}$ indicates stronger evidence that step $s_j$ is incorrect. Implementation
details for $p$-value construction and the selection routine are provided here for
reproducibility; the same calibration split is used both to learn $\mathcal L^*$
and to determine the null distributions $F^{+}_{l,j}$.

\subsection{Robustness analysis on hyperparameter calibration}

ProcessLID relies on a calibration dataset to set two hyperparameters:
\begin{enumerate}[topsep=0pt,itemsep=0ex,partopsep=0ex,parsep=1ex,leftmargin=*]
    \item The positive scalar $\alpha$ that weights the base and prover terms in ProcessLID,
    \[
    R\!\big(E_{\pi,j}\big)\;=\;\Delta m_{\pi}\!\big(E_{\pi,j}\big)\;+\;\alpha\, m_{\mu}\!\big(\Delta E_{\mu,j}\big),
    \]
    \item The subset of best-performing layers $\mathcal L^*$ used in Fisher’s method to aggregate per-layer ProcessLID scores into a single value.
\end{enumerate}

Using the same calibration set, ProcessLID also normalizes the score at each layer into a layer-wise $p$-value before applying Fisher’s method.

To assess the robustness of these hyperparameters and the $p$-value normalization procedure, we study (i) how performance varies as we vary the size of the calibration dataset, and (ii) how well the calibrated hyperparameters transfer across different datasets and base models.

\subsubsection{Impact of calibration dataset size on ProcessLID performance}

\begin{figure}[!htbp]
  \centering
  \includegraphics[width=.49\linewidth]{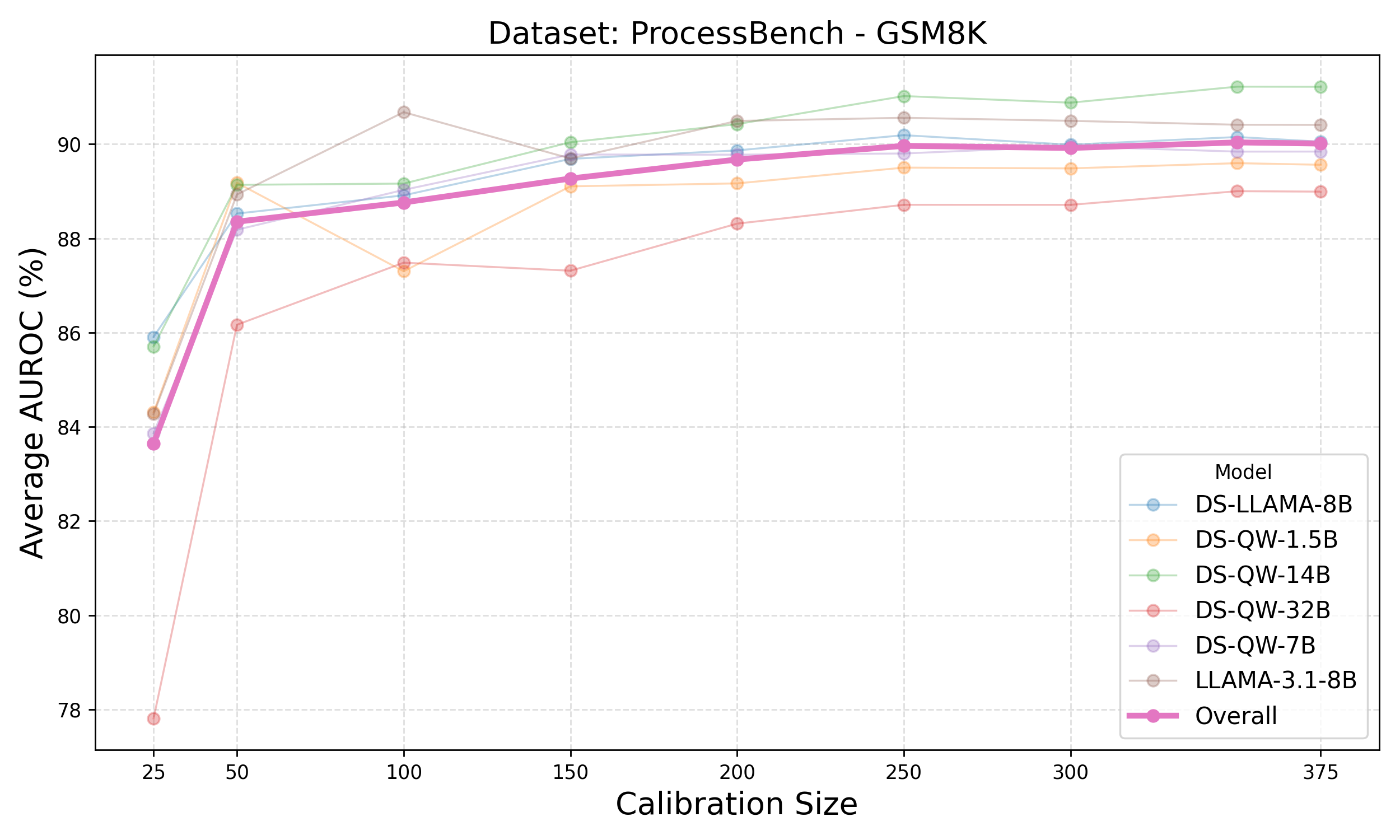}\hfill
  \includegraphics[width=.49\linewidth]{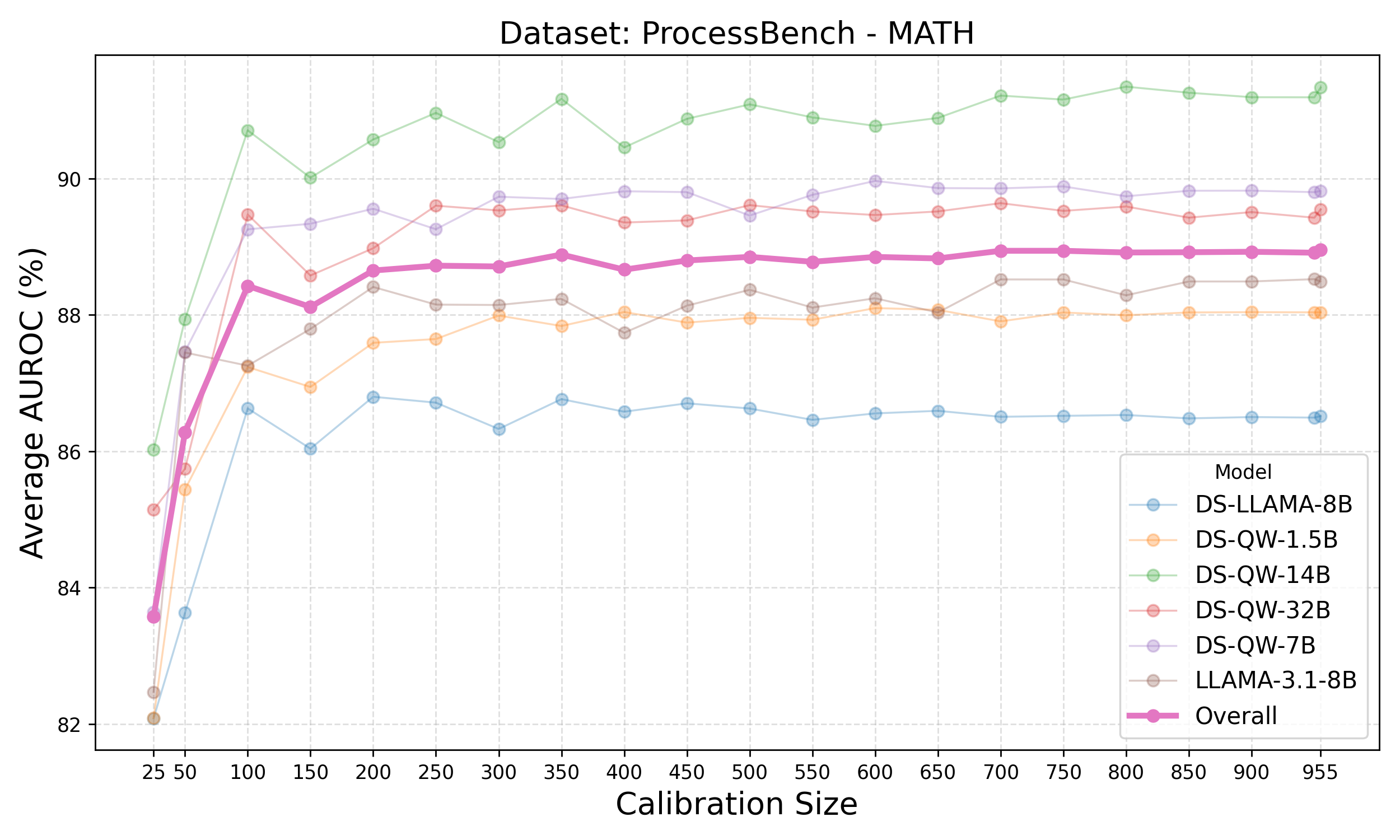}\\[4pt]
  \includegraphics[width=.49\linewidth]{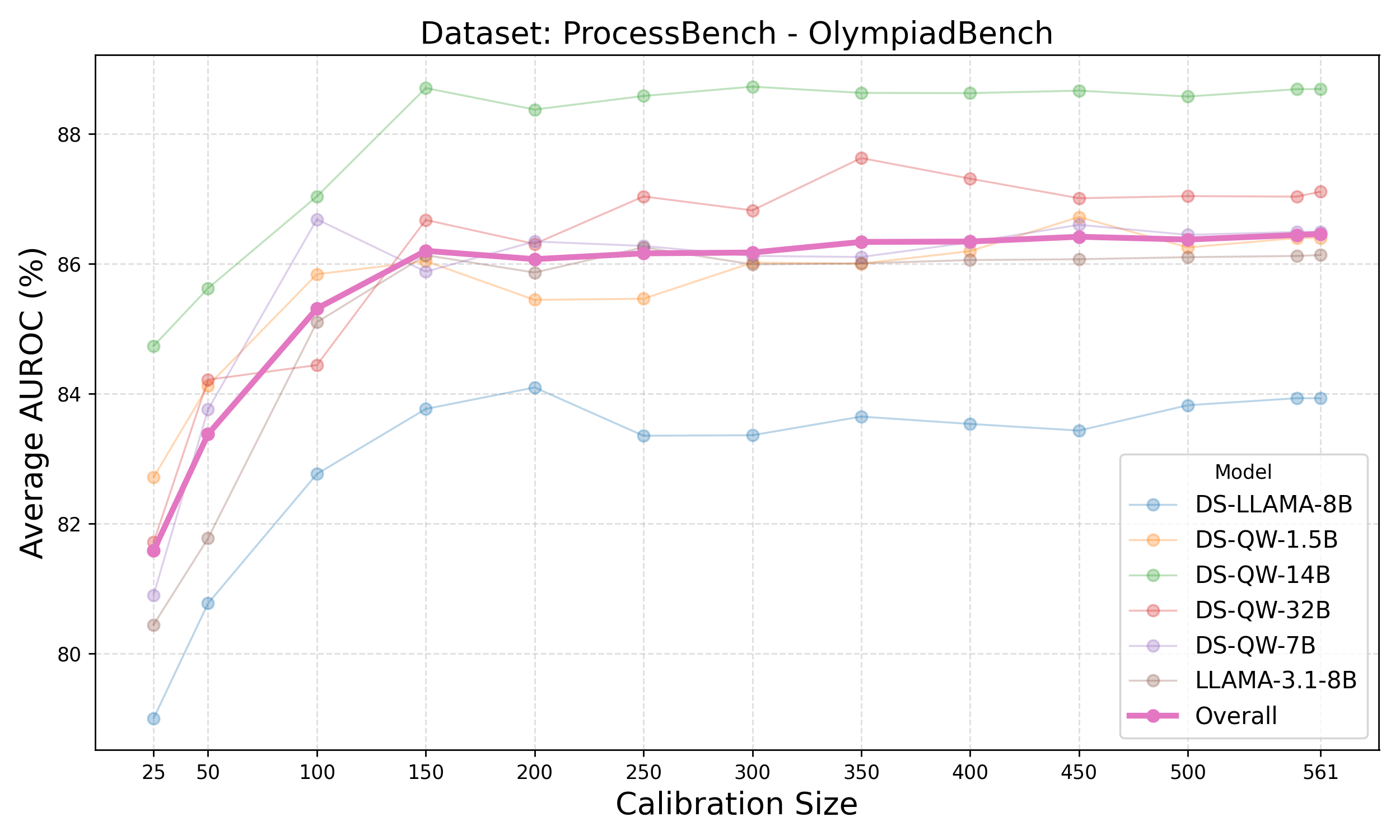}\hfill
  \includegraphics[width=.49\linewidth]{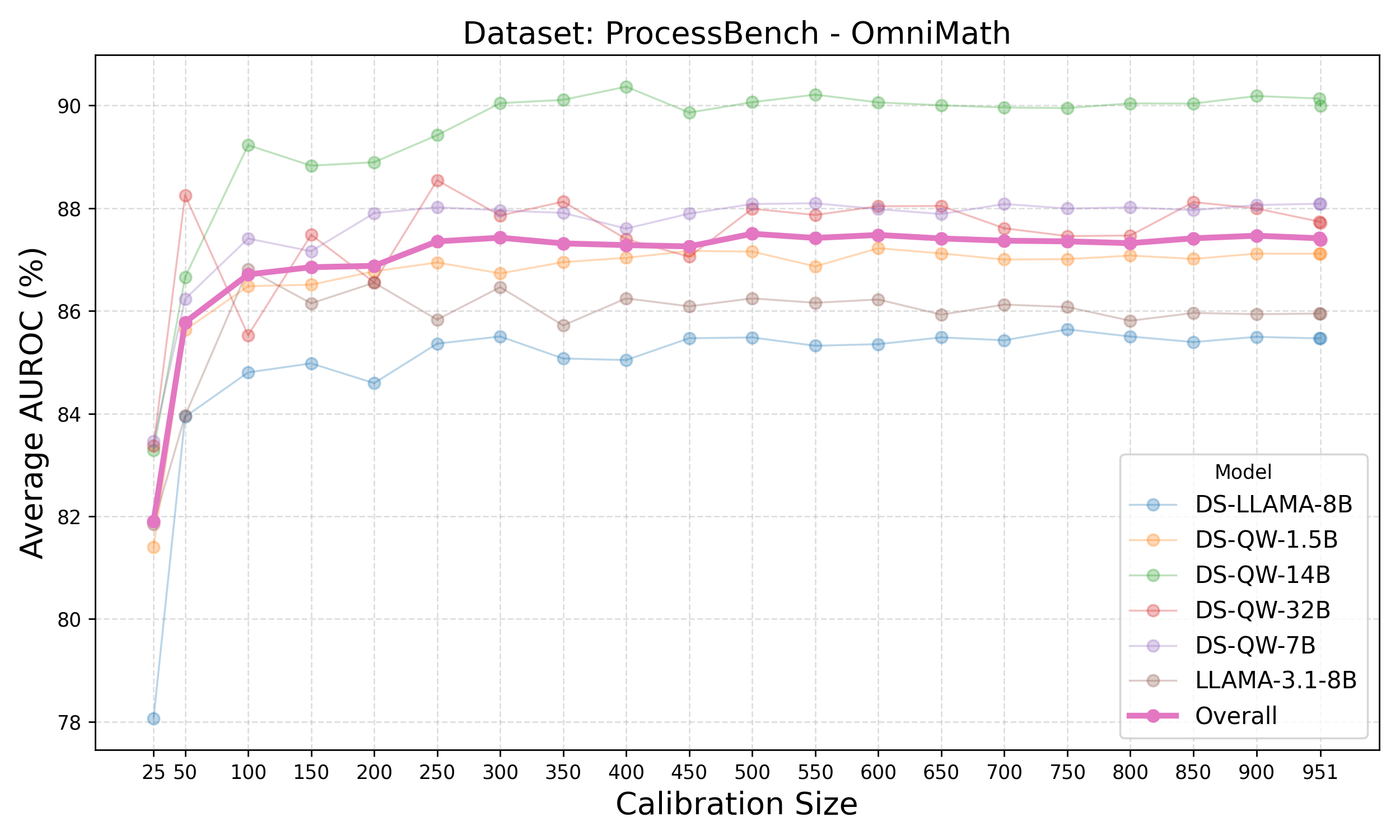}\\[4pt]
  \caption{\label{fig:calibration-size-impact}Calibration dataset size vs. ProcessLID AUROC. For each ProcessBench sub-dataset, we vary the calibration dataset size and plot the average ProcessLID step-level performance with the hyperparameter calibrated at the specified dataset size Semi-transparent lines show per-base-model curves; solid lines are averages over all six base models.}
\end{figure}

In this section, we evaluate how the size of the calibration dataset affects the performance of ProcessLID on the four ProcessBench sub-datasets. For each dataset, we vary the calibration size over $\{25, 50\}$ and then in increments of 50 up to the full dataset, and measure the step-level performance of each base model under the experimental setup described in Section \ref{sec:step-output-level-exp}.

Figure \ref{fig:calibration-size-impact} summarizes the results. Across all four sub-datasets, performance quickly stabilizes once the calibration set contains roughly 150--200 data points, and noticeable degradations only occur when the calibration size drops below 100--150 data points. This indicates that our hyperparameter calibration and $p$-value normalization procedure is highly sample-efficient, requiring as few as 150--200 examples to reach near-optimal performance.

\subsubsection{Transferability of calibrated hyperparameters}

\begin{table}[!htbp]
\centering

\begin{subtable}{\linewidth}\label{tab:hparam-transfer-dataset-1}
\centering
\resizebox{\linewidth}{!}{
\begin{tabular}{lrrrr}
\toprule
 & ProcessBench - GSM8K & ProcessBench - MATH & ProcessBench - OlympiadBench & ProcessBench - OmniMath \\
\midrule
ProcessBench - GSM8K         & 90.05 & 86.50 & 87.86 & 86.79 \\
ProcessBench - MATH          & 77.41 & 86.51 & 82.13 & 81.87 \\
ProcessBench - OlympiadBench & 76.74 & 76.78 & 83.93 & 81.31 \\
ProcessBench - OmniMath      & 76.56 & 77.05 & 81.08 & 85.46 \\
\bottomrule
\end{tabular}
}
\caption{DS-LLAMA-8B}
\end{subtable}

\vspace{0.5em}

\begin{subtable}{\linewidth}\label{tab:hparam-transfer-dataset-2}
\centering
\resizebox{\linewidth}{!}{
\begin{tabular}{lrrrr}
\toprule
 & ProcessBench - GSM8K & ProcessBench - MATH & ProcessBench - OlympiadBench & ProcessBench - OmniMath \\
\midrule
ProcessBench - GSM8K         & 89.56 & 86.84 & 83.04 & 86.71 \\
ProcessBench - MATH          & 81.53 & 88.03 & 82.74 & 85.80 \\
ProcessBench - OlympiadBench & 80.08 & 80.21 & 86.40 & 82.79 \\
ProcessBench - OmniMath      & 79.44 & 81.71 & 80.97 & 87.11 \\
\bottomrule
\end{tabular}
}
\caption{DS-QW-1.5B}
\end{subtable}

\vspace{0.5em}

\begin{subtable}{\linewidth}\label{tab:hparam-transfer-dataset-3}
\centering
\resizebox{\linewidth}{!}{
\begin{tabular}{lrrrr}
\toprule
 & ProcessBench - GSM8K & ProcessBench - MATH & ProcessBench - OlympiadBench & ProcessBench - OmniMath \\
\midrule
ProcessBench - GSM8K         & 89.84 & 83.78 & 84.02 & 81.81 \\
ProcessBench - MATH          & 78.03 & 89.82 & 84.83 & 83.75 \\
ProcessBench - OlympiadBench & 77.99 & 82.16 & 86.49 & 82.06 \\
ProcessBench - OmniMath      & 80.38 & 79.45 & 83.05 & 88.09 \\
\bottomrule
\end{tabular}
}
\caption{DS-QW-7B}
\end{subtable}

\vspace{0.5em}

\begin{subtable}{\linewidth}\label{tab:hparam-transfer-dataset-4}
\centering
\resizebox{\linewidth}{!}{
\begin{tabular}{lrrrr}
\toprule
 & ProcessBench - GSM8K & ProcessBench - MATH & ProcessBench - OlympiadBench & ProcessBench - OmniMath \\
\midrule
ProcessBench - GSM8K         & 91.22 & 88.48 & 85.23 & 87.96 \\
ProcessBench - MATH          & 83.65 & 91.33 & 85.69 & 87.08 \\
ProcessBench - OlympiadBench & 80.49 & 81.94 & 88.69 & 82.53 \\
ProcessBench - OmniMath      & 79.64 & 81.18 & 84.95 & 89.99 \\
\bottomrule
\end{tabular}
}
\caption{DS-QW-14B}
\end{subtable}

\vspace{0.5em}

\begin{subtable}{\linewidth}\label{tab:hparam-transfer-dataset-5}
\centering
\resizebox{\linewidth}{!}{
\begin{tabular}{lrrrr}
\toprule
 & ProcessBench - GSM8K & ProcessBench - MATH & ProcessBench - OlympiadBench & ProcessBench - OmniMath \\
\midrule
ProcessBench - GSM8K         & 88.99 & 85.09 & 78.77 & 83.80 \\
ProcessBench - MATH          & 81.98 & 89.55 & 82.77 & 80.32 \\
ProcessBench - OlympiadBench & 76.62 & 82.47 & 87.11 & 81.55 \\
ProcessBench - OmniMath      & 78.59 & 80.77 & 82.79 & 87.72 \\
\bottomrule
\end{tabular}
}
\caption{DS-QW-32B}
\end{subtable}

\vspace{0.5em}

\begin{subtable}{\linewidth}\label{tab:hparam-transfer-dataset-6}
\centering
\resizebox{\linewidth}{!}{
\begin{tabular}{lrrrr}
\toprule
 & ProcessBench - GSM8K & ProcessBench - MATH & ProcessBench - OlympiadBench & ProcessBench - OmniMath \\
\midrule
ProcessBench - GSM8K         & 90.41 & 89.02 & 83.94 & 87.27 \\
ProcessBench - MATH          & 79.75 & 88.49 & 82.92 & 82.04 \\
ProcessBench - OlympiadBench & 77.41 & 82.22 & 86.13 & 82.76 \\
ProcessBench - OmniMath      & 75.03 & 78.44 & 78.14 & 85.95 \\
\bottomrule
\end{tabular}
}
\caption{LLAMA-3.1-8B}
\end{subtable}

\vspace{0.5em}

\begin{subtable}{\linewidth}
\centering
\resizebox{\linewidth}{!}{
\begin{tabular}{lrrrr}
\toprule
 & ProcessBench - GSM8K & ProcessBench - MATH & ProcessBench - OlympiadBench & ProcessBench - OmniMath \\
\midrule
ProcessBench - GSM8K         & 90.01 & 86.62 & 83.81 & 85.72 \\
ProcessBench - MATH          & 80.39 & 88.96 & 83.51 & 83.48 \\
ProcessBench - OlympiadBench & 78.22 & 80.96 & 86.46 & 82.17 \\
ProcessBench - OmniMath      & 78.27 & 79.77 & 81.83 & 87.39 \\
\bottomrule
\end{tabular}
}
\caption{Overall \label{tab:hparam-transfer-dataset-overall}}
\end{subtable}
\vspace{0.5em}

\caption{\label{tab:hparam-transfer-dataset-all-results} Results of hyperparameter transferability across datasets. Each sub-table corresponds to one base-model. Row names indicate the dataset on which the hyperparameters are calibrated, and column names indicate the dataset to which those hyperparameters are transferred.}
\end{table}

\begin{table}[!htbp]
\centering
\begin{subtable}{\linewidth}
\centering
\resizebox{\linewidth}{!}{
\begin{tabular}{lrrrrrr}
\toprule
 & DS-LLAMA-8B & DS-QW-1.5B & DS-QW-14B & DS-QW-32B & DS-QW-7B & LLAMA-3.1-8B \\
\midrule
DS-LLAMA-8B  & 90.05 & 84.46 & 88.26 & 85.89 & 87.01 & 88.28 \\
DS-QW-1.5B   & 83.94 & 89.56 & 83.92 & 81.18 & 84.66 & 87.35 \\
DS-QW-14B    & 85.96 & 82.92 & 91.22 & 85.30 & 81.14 & 86.55 \\
DS-QW-32B    & 89.26 & 84.06 & 89.87 & 88.99 & 86.79 & 88.38 \\
DS-QW-7B     & 86.74 & 84.82 & 85.72 & 83.06 & 89.84 & 85.81 \\
LLAMA-3.1-8B & 85.93 & 84.38 & 84.37 & 82.97 & 81.71 & 90.41 \\
\bottomrule
\end{tabular}
}
\caption{ProcessBench - GSM8K}
\end{subtable}

\vspace{0.5em}

\begin{subtable}{\linewidth}
\centering
\resizebox{\linewidth}{!}{
\begin{tabular}{lrrrrrr}
\toprule
 & DS-LLAMA-8B & DS-QW-1.5B & DS-QW-14B & DS-QW-32B & DS-QW-7B & LLAMA-3.1-8B \\
\midrule
DS-LLAMA-8B  & 86.51 & 84.74 & 86.41 & 86.96 & 87.07 & 84.42 \\
DS-QW-1.5B   & 83.41 & 88.03 & 83.76 & 85.08 & 88.41 & 83.98 \\
DS-QW-14B    & 83.90 & 79.46 & 91.33 & 86.90 & 82.99 & 84.61 \\
DS-QW-32B    & 84.06 & 83.46 & 87.95 & 89.55 & 87.85 & 84.73 \\
DS-QW-7B     & 81.14 & 85.54 & 82.74 & 83.35 & 89.82 & 83.27 \\
LLAMA-3.1-8B & 83.39 & 78.78 & 86.74 & 85.32 & 85.96 & 88.49 \\
\bottomrule
\end{tabular}
}
\caption{ProcessBench - MATH}
\end{subtable}

\vspace{0.5em}

\begin{subtable}{\linewidth}
\centering
\resizebox{\linewidth}{!}{
\begin{tabular}{lrrrrrr}
\toprule
 & DS-LLAMA-8B & DS-QW-1.5B & DS-QW-14B & DS-QW-32B & DS-QW-7B & LLAMA-3.1-8B \\
\midrule
DS-LLAMA-8B  & 83.93 & 83.03 & 84.32 & 83.99 & 85.45 & 82.66 \\
DS-QW-1.5B   & 79.22 & 86.40 & 80.03 & 81.71 & 83.40 & 82.50 \\
DS-QW-14B    & 78.88 & 77.10 & 88.69 & 84.67 & 84.12 & 83.56 \\
DS-QW-32B    & 78.99 & 77.49 & 85.91 & 87.11 & 82.52 & 84.97 \\
DS-QW-7B     & 76.94 & 80.45 & 81.25 & 82.35 & 86.49 & 81.71 \\
LLAMA-3.1-8B & 75.96 & 80.32 & 81.00 & 79.68 & 82.34 & 86.13 \\
\bottomrule
\end{tabular}
}
\caption{ProcessBench - OlympiadBench}
\end{subtable}

\vspace{0.5em}

\begin{subtable}{\linewidth}
\centering
\resizebox{\linewidth}{!}{
\begin{tabular}{lrrrrrr}
\toprule
 & DS-LLAMA-8B & DS-QW-1.5B & DS-QW-14B & DS-QW-32B & DS-QW-7B & LLAMA-3.1-8B \\
\midrule
DS-LLAMA-8B  & 85.46 & 81.98 & 85.46 & 84.71 & 86.50 & 83.72 \\
DS-QW-1.5B   & 81.69 & 87.11 & 84.64 & 82.80 & 84.81 & 82.17 \\
DS-QW-14B    & 78.73 & 79.62 & 89.99 & 86.05 & 83.79 & 82.97 \\
DS-QW-32B    & 81.92 & 77.40 & 87.74 & 87.72 & 84.71 & 83.71 \\
DS-QW-7B     & 79.93 & 82.05 & 84.71 & 83.31 & 88.09 & 82.30 \\
LLAMA-3.1-8B & 79.26 & 81.84 & 82.57 & 81.91 & 82.34 & 85.95 \\
\bottomrule
\end{tabular}
}
\caption{ProcessBench - Omnimath}
\end{subtable}

\vspace{0.5em}

\begin{subtable}{\linewidth}
\centering
\resizebox{\linewidth}{!}{
\begin{tabular}{lrrrrrr}
\toprule
 & DS-LLAMA-8B & DS-QW-1.5B & DS-QW-14B & DS-QW-32B & DS-QW-7B & LLAMA-3.1-8B \\
\midrule
DS-LLAMA-8B  & 86.49 & 83.55 & 86.11 & 85.39 & 86.50 & 84.77 \\
DS-QW-1.5B   & 82.07 & 87.78 & 83.09 & 82.69 & 85.32 & 84.00 \\
DS-QW-14B    & 81.87 & 79.78 & 90.31 & 85.73 & 83.01 & 84.42 \\
DS-QW-32B    & 83.56 & 80.60 & 87.87 & 88.34 & 85.47 & 85.45 \\
DS-QW-7B     & 81.19 & 83.22 & 83.61 & 83.02 & 88.56 & 83.27 \\
LLAMA-3.1-8B & 81.13 & 81.33 & 83.67 & 82.47 & 83.09 & 87.74 \\
\bottomrule
\end{tabular}
}
\caption{Overall \label{tab:hparam-transfer-model-overall}}
\end{subtable}

\vspace{0.5em}

\caption{\label{tab:hparam-transfer-model-all-results} Results of hyperparameter transferability across models. Each sub-table corresponds to one ProcessBench sub-dataset. Row names indicate the model on which the hyperparameters are calibrated, and column names indicate the model to which those hyperparameters are transferred.}
\end{table}

We first evaluate how well the calibrated hyperparameters transfer across the sub-datasets in ProcessBench. For each base model and source dataset, we calibrate the hyperparameters on that dataset and then transfer them to all other datasets with the same base model, measuring the step-level performance under the experimental setup described in Section~\ref{sec:step-output-level-exp}. The detailed results are reported in Table~\ref{tab:hparam-transfer-dataset-all-results}.

We then evaluate how well the calibrated hyperparameters transfer across base models. For each dataset and source model, we calibrate the hyperparameters on that model and then transfer them to all other base models with the same dataset, again using the step-level setup in Section~\ref{sec:step-output-level-exp}. The corresponding results are shown in Table~\ref{tab:hparam-transfer-model-all-results}.

From Table~\ref{tab:hparam-transfer-dataset-overall} and Table~\ref{tab:hparam-transfer-model-overall}, which report results averaged over all base models and all datasets respectively, we observe that transferring hyperparameters across datasets leads to an average performance drop of only $6.14$ AUROC, while transferring them across models leads to an average drop of $4.62$ AUROC. In both cases, the degradation is small, indicating that our calibrated hyperparameters are highly robust to changes in both datasets and base models.

\subsection{Analysis on the Neighborhood Size in LID Computation}\label{app:nn-analysis}

\begin{figure}[!htbp]
  \centering
  \includegraphics[width=.49\linewidth]{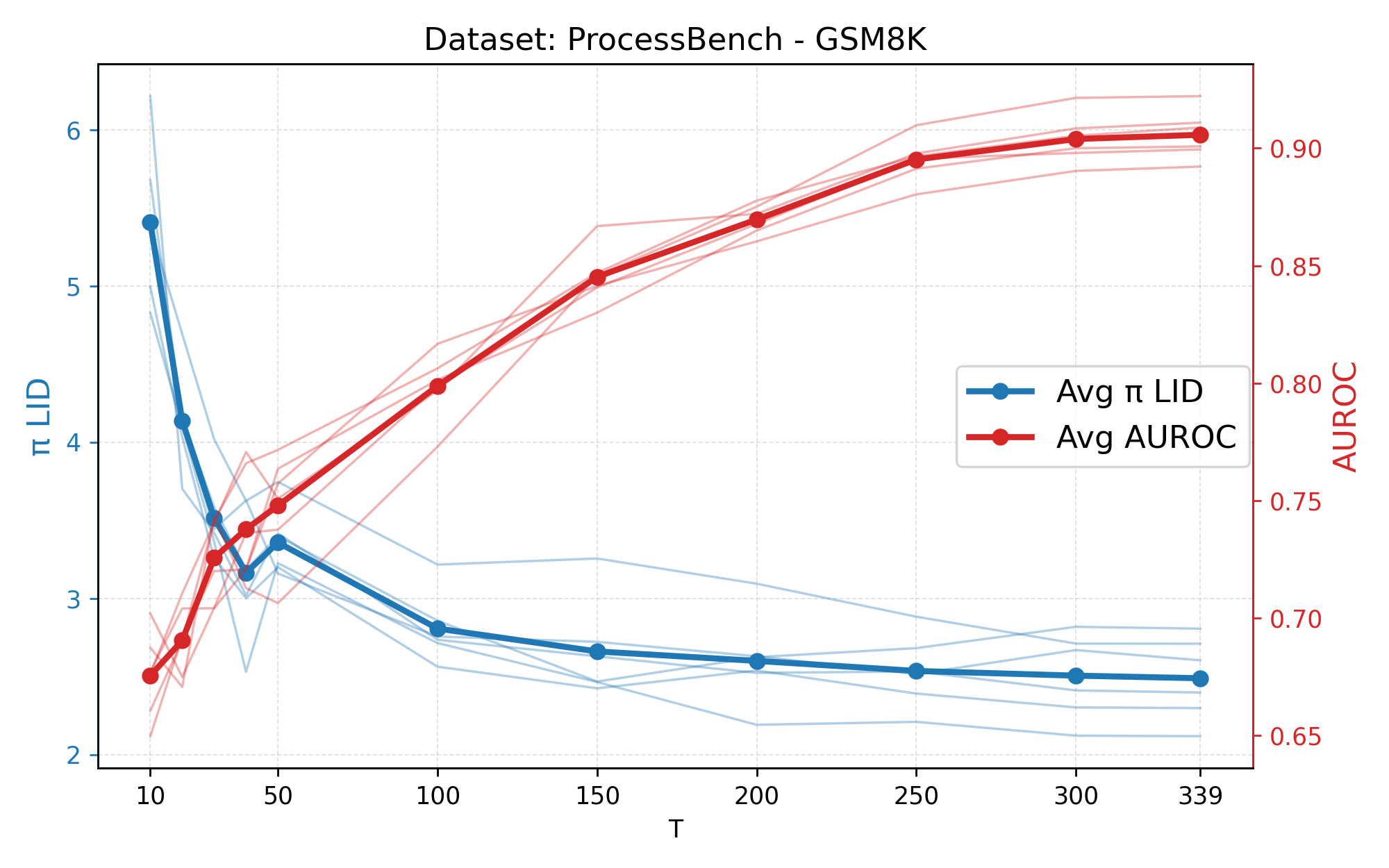}\hfill
  \includegraphics[width=.49\linewidth]{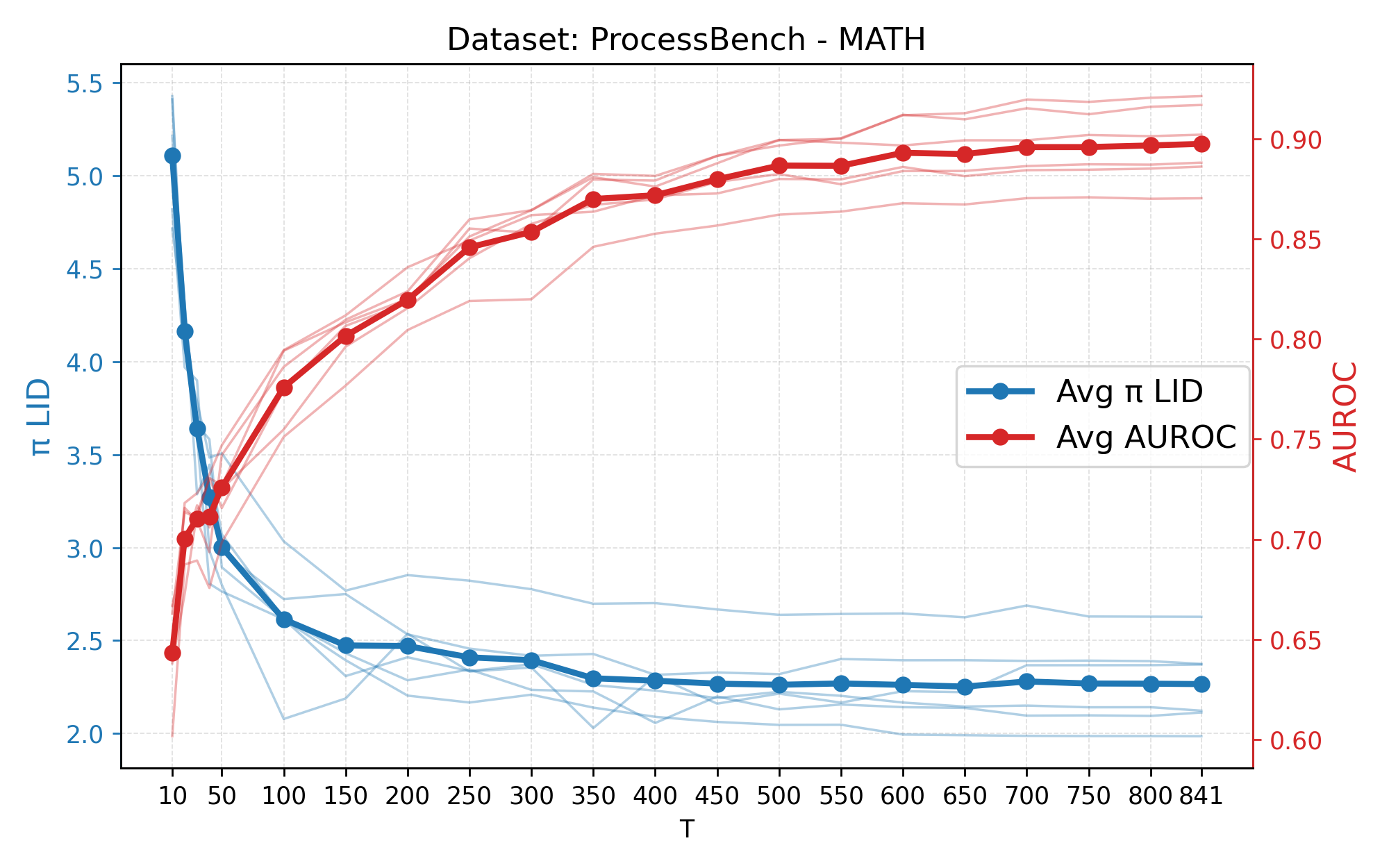}\\[4pt]
  \includegraphics[width=.49\linewidth]{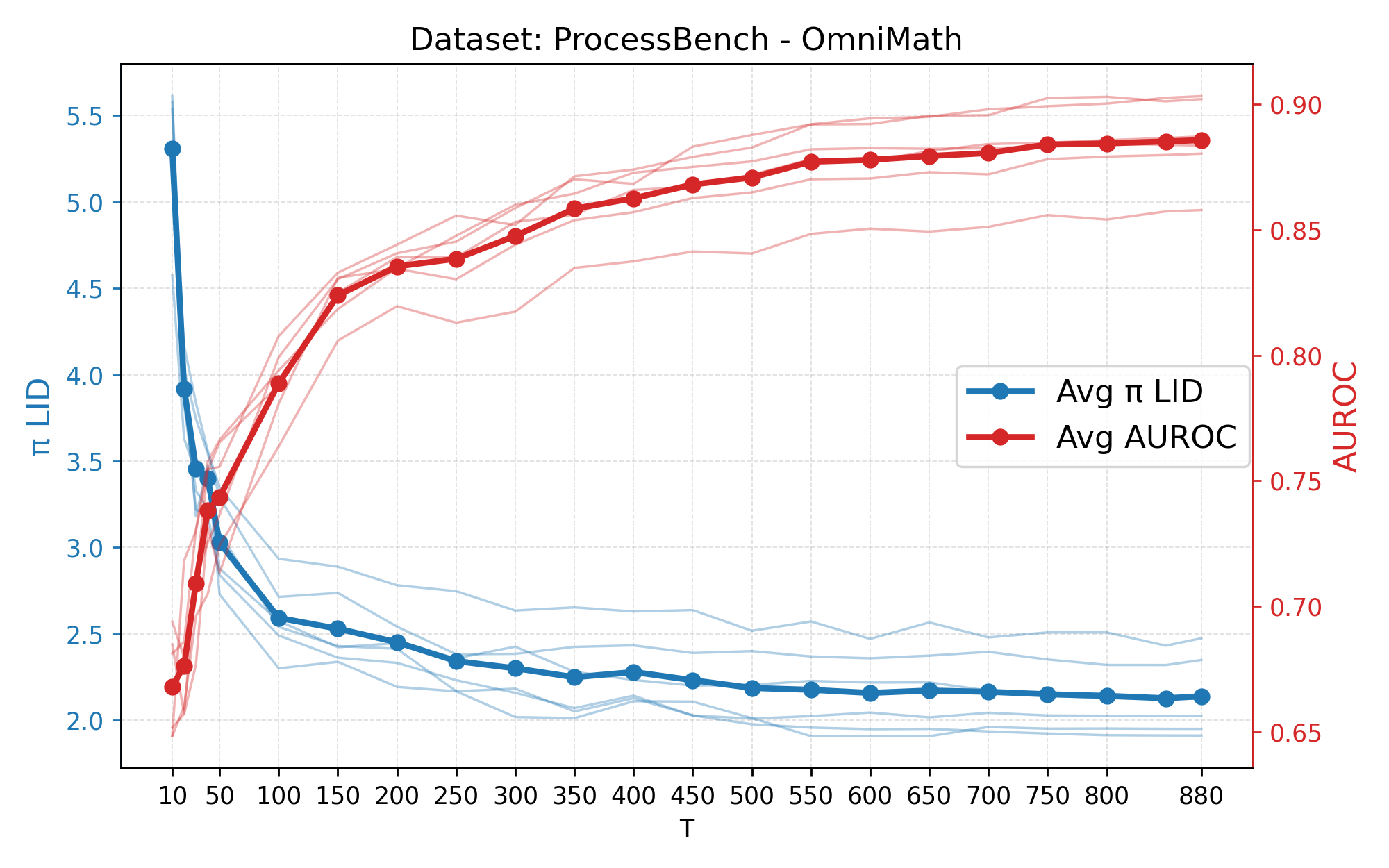}\hfill
  \includegraphics[width=.49\linewidth]{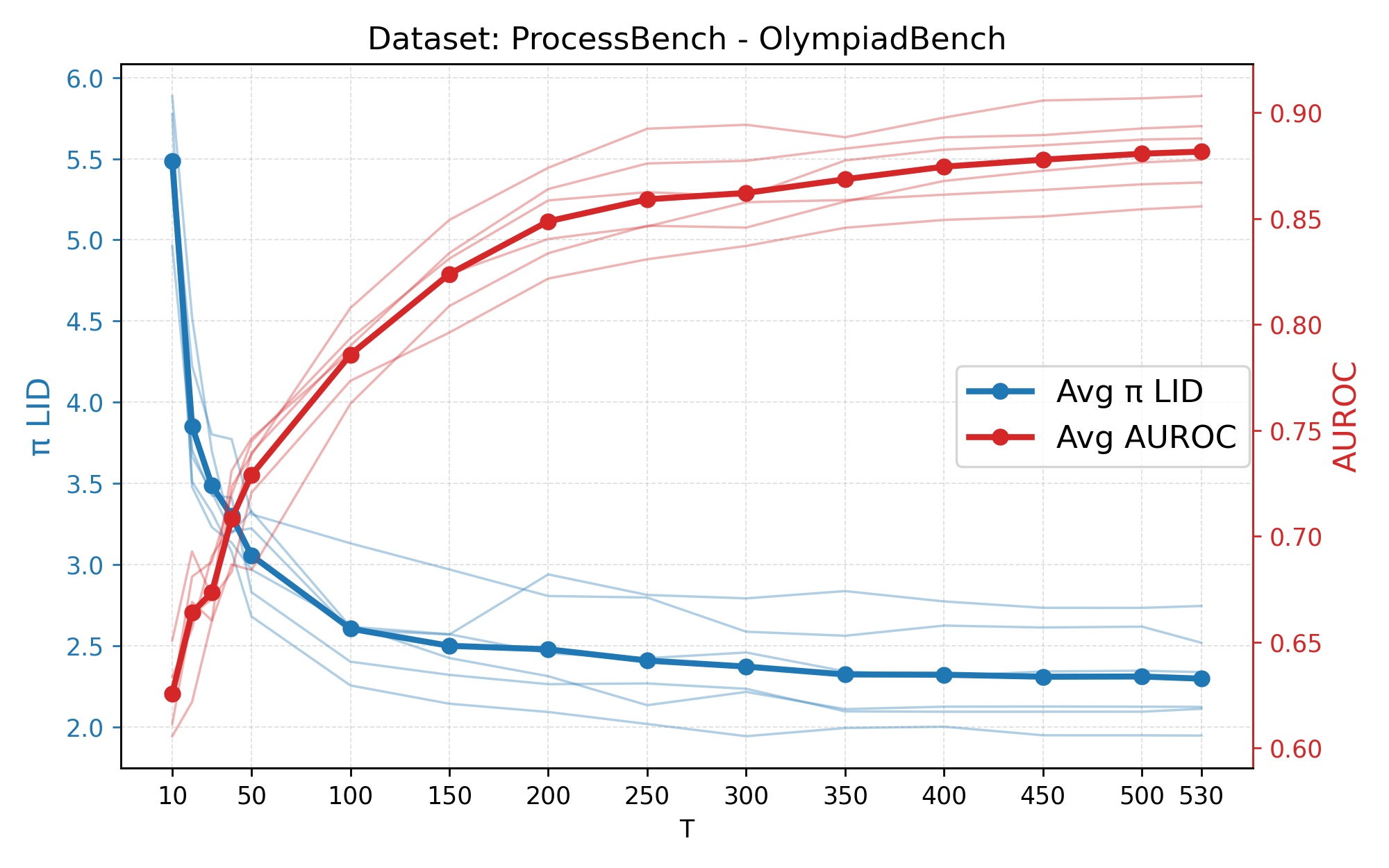}\\[4pt]
  \caption{\label{fig:nn-impact}{Neighborhood size \(T\) vs.\ base-model LID and ProcessLID AUROC.}
  For each ProcessBench sub-dataset, we vary \(T\) (the number of nearest neighbors used to compute LID) and plot the average base-model LID \(m_\pi(E)\) (blue) and the ProcessLID step-level performance (red).
  Semi-transparent lines show per–base-model curves; solid lines are averages over all six base models.}
\end{figure}

\textbf{Setup} To study how the neighborhood size \(T\) affects both the LID statistic and downstream performance, we sweep \(T\) from \(10\) up to the number of trajectories available at a given step index within each ProcessBench sub-dataset (see row "$\#$ of Trajectories" in Table \ref{tab:processbench-stats} for maximum neighborhood size). For each \(T\), and for each base model \(\pi\) (with the prover \(\mu\) fixed to DS–QW–14B) described in Section \ref{sec:step-output-level-exp}, we compute:
(i) the mean base-model LID \(m_\pi(E)\) and
(ii) the ProcessLID step-level AUROC.

\textbf{Findings} Figure \ref{fig:nn-impact} presents the results. Across all four subsets, the base-model LID \(m_\pi(E)\) shows a characteristic pattern as \(T\) grows:
a sharp initial decrease followed by a plateau once \(T\) reaches a sufficiently large neighborhood size.
The ProcessLID AUROC exhibits the complementary trend:
an initial increase followed by a plateau.
This alignment suggests that once the local neighborhood is large enough to reliably estimate LID, further increases in \(T\) yield diminishing returns in ProcessLID's performance.

\textbf{Practical guidance} In practice, we recommend choosing the smallest \(T\) that places \(m_\pi(E)\) in its plateau regime, i.e., the smallest \(T\) beyond which \(m_\pi(E)\) changes negligibly with additional neighbors. This choice preserves performance while controlling compute, which is especially important on larger datasets where nearest-neighbor search dominates runtime.
Empirically, the following values were near-optimal in our experiment setup:
\(T{=}300\) for {GSM8K},
\(T{=}600\) for {MATH},
\(T{=}700\) for {OmniMath}, and
\(T{=}400\) for {OlympiadBench}.

\subsection{Embedding Extraction and Inference Procedure Details}\label{app:embed-extract-inference-details}

Given a question $Q$ and a partial reasoning trajectory $S_{1:j}$ produced by an LLM $\pi$, we format them using the conversation template in Table \ref{tab:conv-template}. The formatted conversation is then fed to $\pi$ in two settings: (i) \textit{{Embedding Extraction}} We extract the embeddings at the last token of the formatted conversation; or (ii) \textit{{Rollout}} We continue generation using $\pi$ to complete $S_{1:j}$ with the maximum total token length set to 2800.

Using a single template for both settings standardizes inputs across models and experiments.

\begin{table}[!htbp]
  \centering
  \begin{tabular}{@{}>{\ttfamily\footnotesize\raggedright\arraybackslash}p{\linewidth}@{}}
    \toprule
    \textbf{System:} \{System prompt\}\\\\
    \textbf{User:} Now here is a new question for you to solve: \{Question $Q$\}\\\\
    \textbf{Assistant:} \{Partial trajectory $S_{1:j}$\}\\
    \bottomrule
  \end{tabular}
  \vspace{5pt}
  \caption{\label{tab:conv-template}Conversation template used for embedding extraction and rollout. Content of the system prompt is provided in table \ref{tab:system-prompt}}
\end{table}

\begin{table}[!htbp]
  \centering
  \begin{tabular}{@{}>{\ttfamily\footnotesize\raggedright\arraybackslash}p{\linewidth}@{}}
    \toprule
    You are a helpful assistant that solves math problems by reasoning step-by-step.\\\\
    Begin every response with `<think>` to initiate your reasoning process.\\\\
    Break each problem into clear, logical steps that explain your thought process before arriving at the final solution:\\\\
    - Avoid trivial one-line computations: group related operations into a coherent step with context.\\\\
    - Do **not** split a single logical inference or calculation across multiple steps, nor solve the entire problem in one step.\\\\
    Finally, you must present your final answer at the end enclosed in \$\textbackslash boxed\{…\}\$.\\\\
    Below are a few worked examples of math problems. \\\\
    Carefully observe the structure and flow of the reasoning steps in each example, paying close attention to how each step builds on the previous one. \\\\
    Use these examples as templates for your own step-by-step solutions.\\\\
    \{Example question and solution\}\\\\
    \bottomrule
  \end{tabular}
    \vspace{5pt}
  \caption{\label{tab:system-prompt}System prompt used for embedding extraction and rollout.}
\end{table}

\subsection{Computing Length-Normalized Entropy}
\label{app:ln-entropy}
For a model vocabulary of size $|\mathcal{V}|$ and token-level predictive probabilities $p \in \Delta^{|\mathcal{V}|-1}$ (from a softmax over logits), we approximate the token entropy by retaining only the top-$K$ probabilities and aggregating the remaining tail mass in two complementary ways. We use $K=64$ in all experiments.

\textbf{Top-$K$ split and tail mass}
Let $S_K \subset \mathcal{V}$ be the indices of the $K$ largest probabilities and write
\[
p_{\text{top}}(v) =
\begin{cases}
p(v), & v \in S_K,\\
0, & \text{otherwise,}
\end{cases}
\qquad
m_{\text{tail}} \;=\; \sum_{v \notin S_K} p(v) \;=\; 1 - \sum_{v \in S_K} p(v).
\]
We never renormalize $p_{\text{top}}$; the tail is modeled explicitly so that the full distribution still sums to $1$.

\textbf{Two tail models}
We form two approximations for the unknown tail distribution:

\begin{enumerate}[topsep=0pt,itemsep=0ex,partopsep=0ex,parsep=1ex,leftmargin=*]
\item {Uniform tail} over the $|\mathcal{V}|-K$ unseen types:
\[
\tilde{p}_{\mathrm{uni}}(v) =
\begin{cases}
p(v), & v \in S_K,\\[2pt]
\displaystyle \frac{m_{\text{tail}}}{|\mathcal{V}|-K}, & v \notin S_K.
\end{cases}
\]
Its entropy is
\[
H_{\mathrm{uni}}\;=\; - \sum_{v \in S_K} p(v)\,\log p(v)\;-\; m_{\text{tail}}\log\!\left(\frac{m_{\text{tail}}}{|\mathcal{V}|-K}\right).
\]

\item {Collapsed tail} into a single ``other'' symbol $\langle\text{other}\rangle$:
\[
\tilde{p}_{\mathrm{col}}(v) =
\begin{cases}
p(v), & v \in S_K,\\
m_{\text{tail}}, & v=\langle\text{other}\rangle,
\end{cases}
\]
with entropy
\[
H_{\mathrm{col}} \;=\; - \sum_{v \in S_K} p(v)\,\log p(v)\;-\; m_{\text{tail}} \log m_{\text{tail}}.
\]
\end{enumerate}

\textbf{Token entropy and step LN entropy}
We average the two token-level entropies to hedge between the two tail assumptions:
\[
H_{\text{token}} \;=\; \tfrac{1}{2}\,\big(H_{\mathrm{uni}} + H_{\mathrm{col}}\big).
\]
For a reasoning step consisting of a sequence of tokens $(t_1,\dots,t_L)$, the {length-normalized} entropy is the simple average:
\[
\mathrm{LN}\text{-}\mathrm{Entropy} \;=\; \frac{1}{L} \sum_{\ell=1}^{L} H_{\text{token}}(t_\ell).
\]

\subsection{Additional Step-level Benchmarking Results}\label{app:step-level-pool-auroc}
Table \ref{tab:step-level-pool-auroc} reports the step-level AUROC computed by combining scores from {all} steps and evaluating one AUROC (i.e., without first computing AUROC per step and then averaging).

\begin{table}[!htbp]
    \centering
    \resizebox{\linewidth}{!}{
        \begin{tabular}{l | cccccc | c}
        \toprule
        \textbf{Method / Model} & \textbf{LLAMA-3.1-8B} & \textbf{DS-QW-1.5B} &
        \textbf{DS-QW-7B} & \textbf{DS-LLAMA-8B} &
        \textbf{DS-QW-14B} & \textbf{DS-QW-32B} &
        \textbf{\textit{Average}} \\
        
        \midrule
        \multicolumn{8}{c}{{ProcessBench GSM8K}}\\
        \midrule
        Random & - & - & - & - & - & - & 49.90 \\
        CoT Entropy & - & - & - & - & - & - & 83.37 \\
        LN Entropy & 68.14 & 70.02 & 73.55 & 68.40 & 75.13 & 72.52 & 71.29 \\ 
        Chain of Embeddings & 52.88 & 66.36 & 69.50 & 61.75 & 59.15 & 68.59 & 63.04 \\
        Vanilla LID & 74.06 & 76.35 & 71.68 & 68.20 & 77.41 & 75.46 & 73.86 \\
        ProcessLID (Ours) & \textbf{87.82} & \textbf{87.59} & \textbf{86.97} & \textbf{86.81} & \textbf{89.81} & \textbf{88.40} & \textbf{87.90} \\

        \midrule
        \multicolumn{8}{c}{{ProcessBench MATH}} \\
        \midrule
        Random & - & - & - & - & - & - & 49.50 \\
        CoT Entropy & - & - & - & - & - & - & 79.67 \\
        LN Entropy & 65.58 & 70.24 & 70.21 & 67.77 & 71.51 & 70.55 & 69.31 \\ 
        Chain of Embeddings & 59.66 & 69.72 & 72.40 & 73.30 & 71.56 & 76.53 & 70.53 \\
        Vanilla LID & 73.91 & 75.64 & 73.40 & 69.49 & 76.46 & 72.30 & 73.53 \\
        ProcessLID (Ours) & \textbf{83.11} & \textbf{82.36} & \textbf{84.11} & \textbf{80.99} & \textbf{88.08} & \textbf{87.72} & \textbf{84.40} \\

        \midrule
        \multicolumn{8}{c}{{ProcessBench OmniMath}} \\
        \midrule
        Random & - & - & - & - & - & - & 51.29 \\
        CoT Entropy & - & - & - & - & - & - & 75.19  \\
        LN Entropy & 66.44 & 70.05 & 70.59 & 68.92 & 71.84 & 71.39 & 69.87 \\
        Chain of Embeddings & 55.71 & 69.47 & 73.75 & 73.27 & 70.30 & 75.45 & 69.66 \\
        Vanilla LID & 70.88 & 74.55 & 73.48 & 67.76 & 74.23 & 75.82 & 72.79 \\
        ProcessLID (Ours) & \textbf{82.26} & \textbf{82.27} & \textbf{84.07} & \textbf{79.54} & \textbf{85.75} & \textbf{86.31} & \textbf{83.36} \\

        \midrule
        \multicolumn{8}{c}{{ProcessBench OlympiadBench}} \\
        \midrule
        Random & - & - & - & - & - & - & 50.36 \\
        CoT Entropy & - & - & - & - & - & - &72.94 \\
        LN Entropy & 66.25 & 70.53 & 70.78 & 68.34 & 72.45 & 72.32 & 70.11 \\
        Chain of Embeddings & 60.79 & 71.62 & 74.77 & 73.64 & 71.85 & 77.53 & 71.7 \\
        Vanilla LID & 73.15 & 72.57 & 69.80 & 65.88 & 70.59 & 71.84 & 70.64 \\
        ProcessLID (Ours) & \textbf{83.75} & \textbf{85.08} & \textbf{83.99} & \textbf{81.36} & \textbf{86.61} & \textbf{86.43} & \textbf{84.54} \\
        
        \bottomrule
        \end{tabular}
    }
    \vspace{5pt}
    \caption{\label{tab:step-level-pool-auroc} Main results of step-level AUROC by combining scores from all steps and evaluating one AUROC for each sub-dataset for {ProcessBench}. Best results are in \textbf{bold}.}
\end{table}

\subsection{Additional Prover Model Ablation Results}\label{app:model-ablation}

\begin{figure}[!htbp]
  \centering
  \includegraphics[width=.49\linewidth]{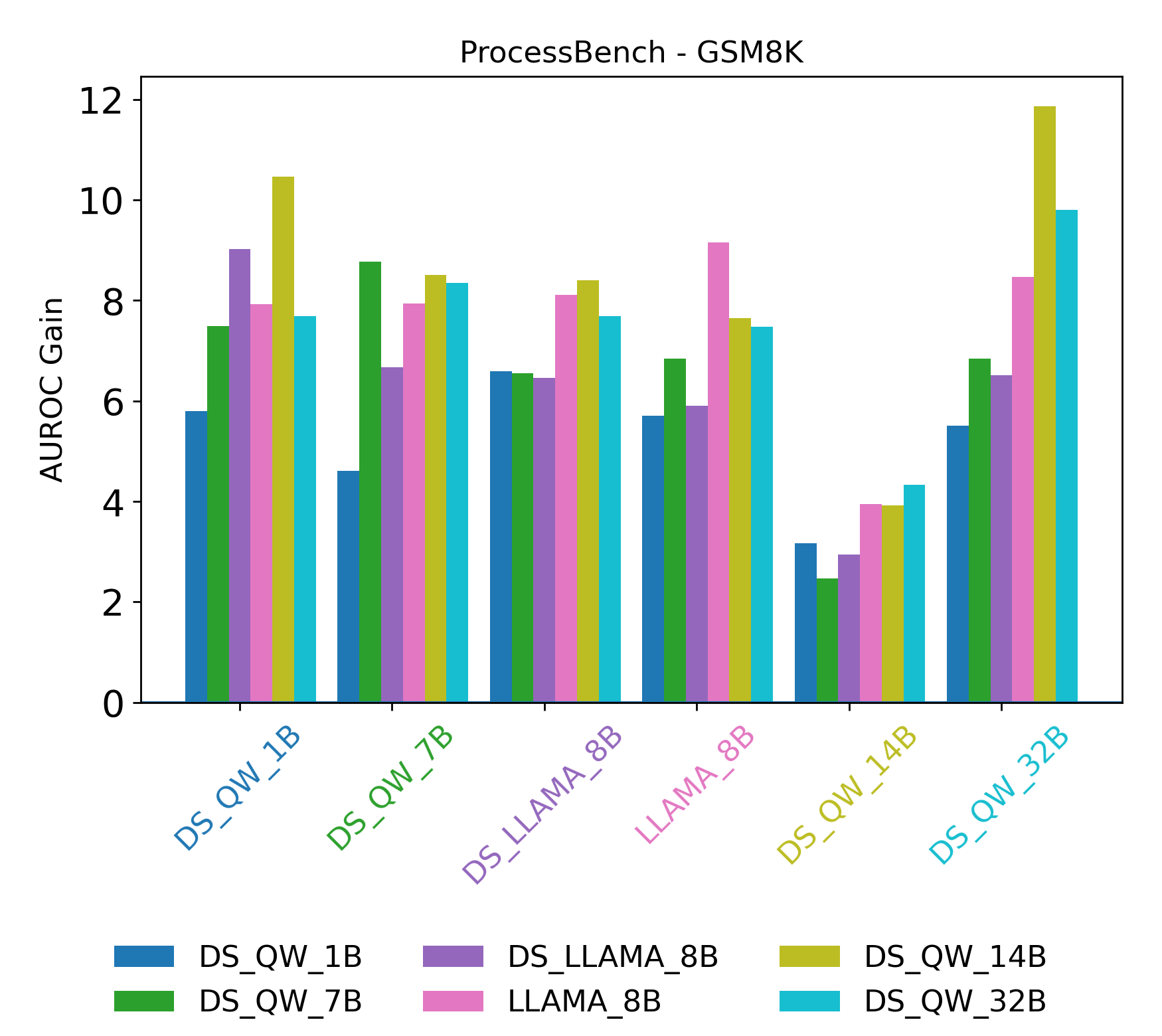}\hfill
  \includegraphics[width=.49\linewidth]{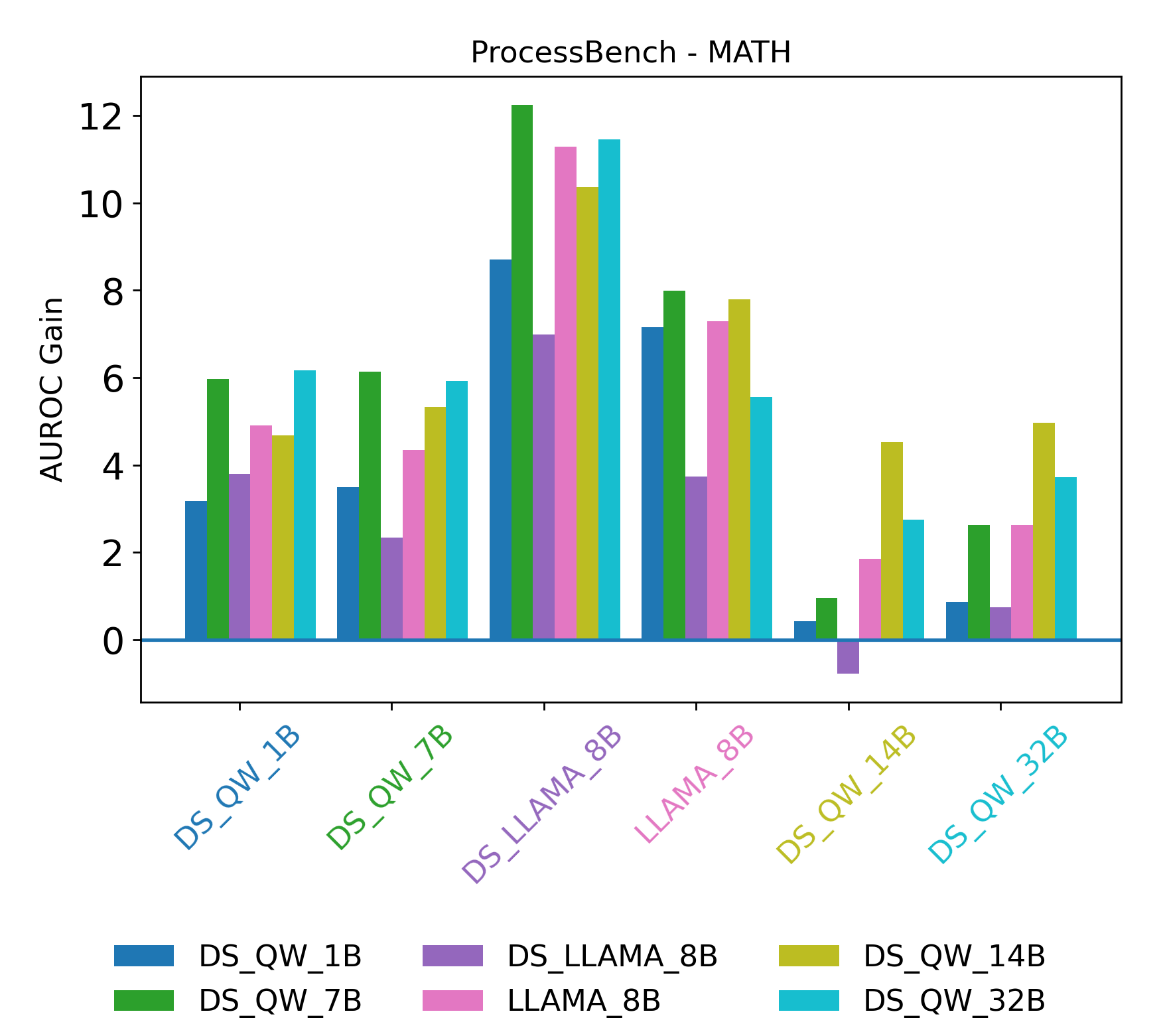}\\
  \includegraphics[width=.49\linewidth]{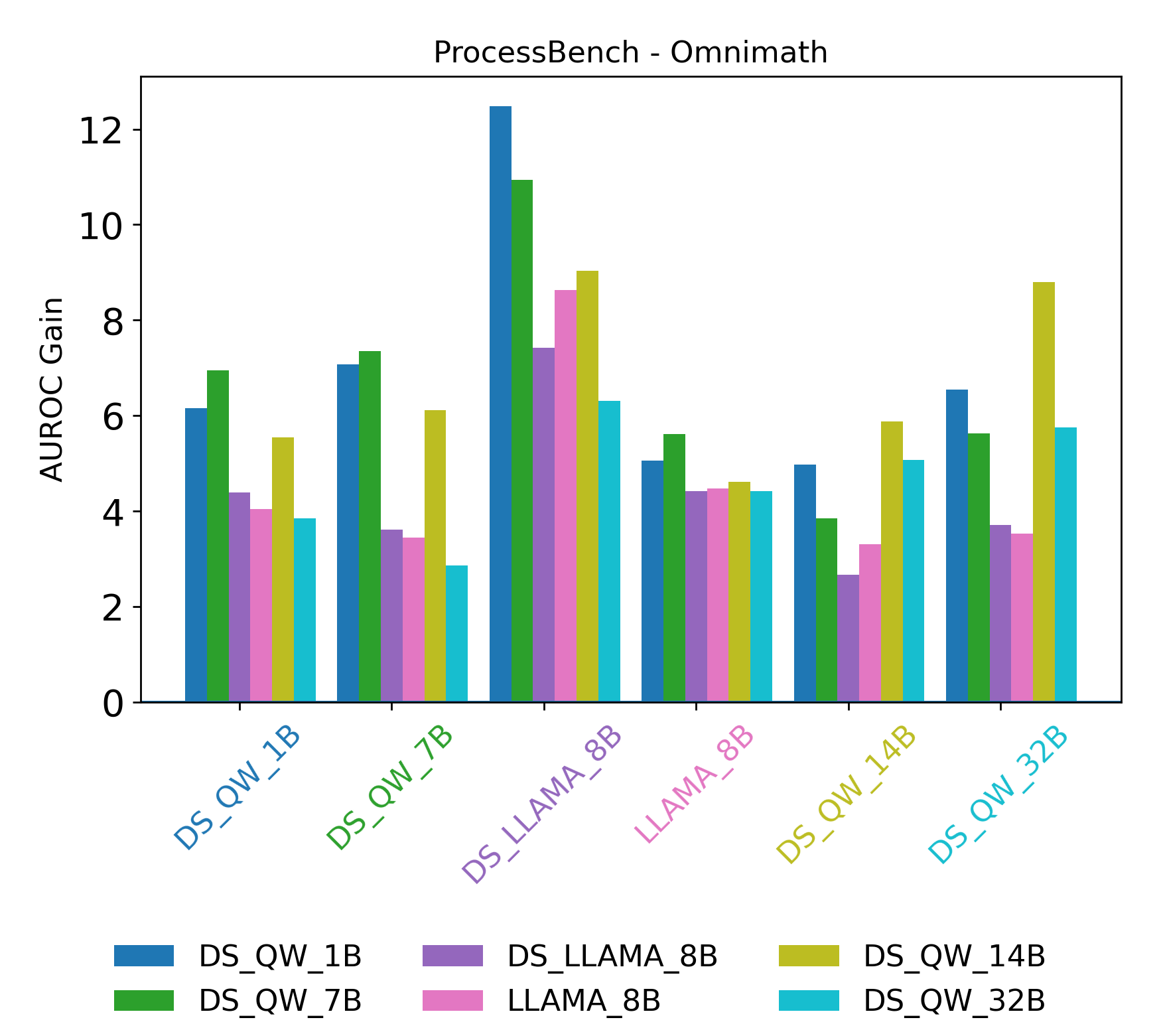}\hfill
  \includegraphics[width=.49\linewidth]{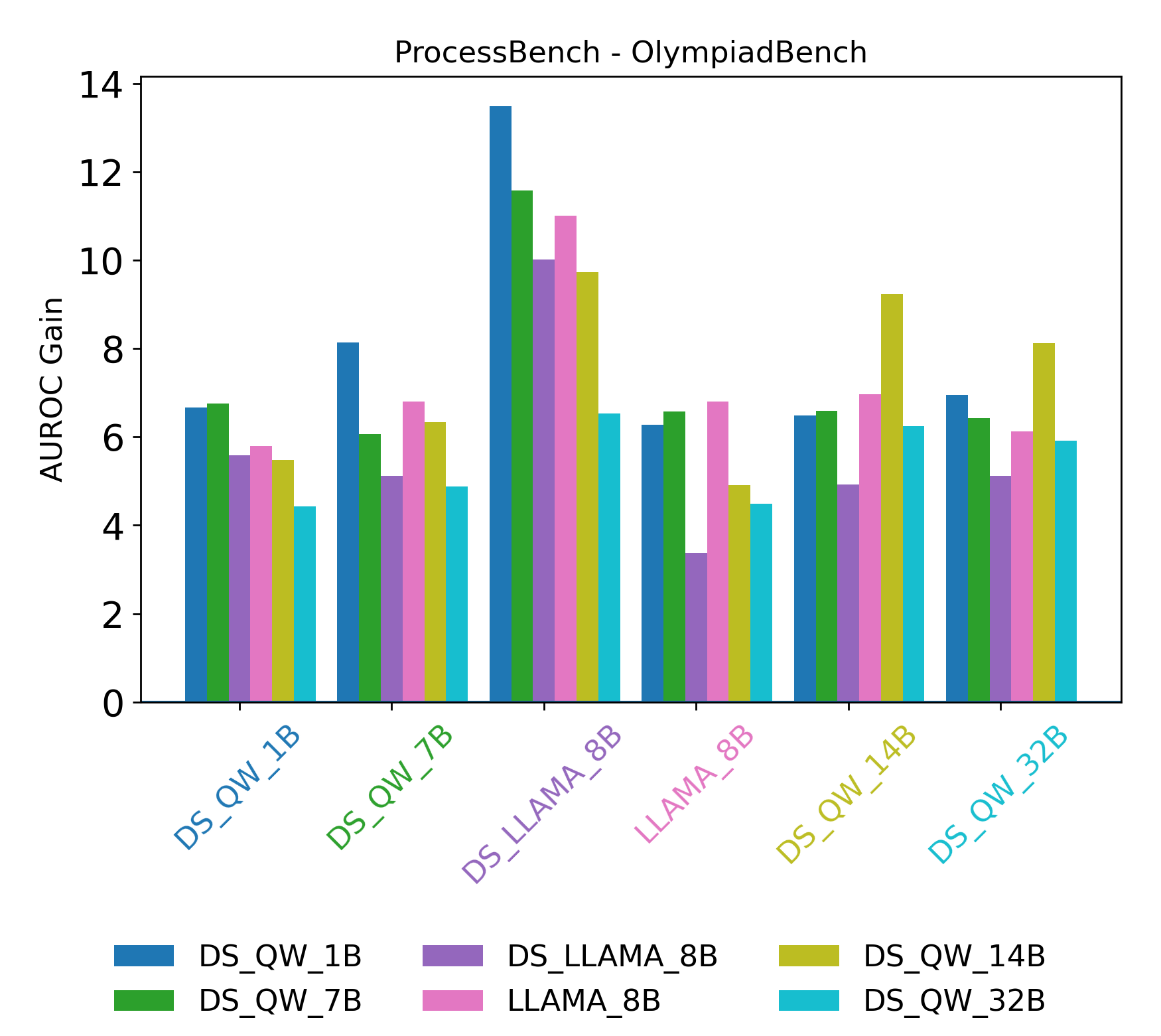}\\

  \caption{\label{fig:add-model-ablation} AUROC improvement from adding a prover $\mu$, relative to the \textit{w/o Prover} formulation (Section \ref{sec:component-ablation}). Bars are grouped by base model $\pi$ (x-axis). Within each base model, bars correspond to candidate provers (legend), ordered by increasing parameter size.}
\end{figure}

Figure \ref{fig:add-model-ablation} presents the prover model ablation results described in \ref{sec:model-ablation} for the four sub-datasets of {ProcessBench}.

\subsection{Formal Definition on Residual and Alignment}\label{app:align-sep-details}

In the main text (Section~\ref{sec:align-sep}), we introduced \emph{Alignment} at a high level as the correctness information contributed by the prover signal that is not already captured by the base signal. Here we provide the formal definitions.

\paragraph{Signals.}  
For each labeled reasoning step $s_{i,j}$, we define:
\begin{itemize}[topsep=0pt,itemsep=0ex,partopsep=0ex,parsep=1ex,leftmargin=*]
    \item The base model signal: the Step LID Delta  
    \[
    \Delta m_{\pi}(E^{(i)}_{\pi,j}) := m_{\pi}(E^{(i)}_{\pi,j}) - m_{\pi}(E^{(i)}_{\pi,j-1}).
    \]
    \item The prover signal: the LID Embedding Delta  
    \[
    m_{\mu}(\Delta E^{(i)}_{\mu,j}) := m_{\mu}(E^{(i)}_{\mu,j} - E^{(i)}_{\mu,j-1}).
    \]
    \item The ProcessLID signal:  
    \[
    R^{(i)}_j = \Delta m_{\pi}(E^{(i)}_{\pi,j}) + \alpha \, m_{\mu}(\Delta E^{(i)}_{\mu,j}).
    \]
\end{itemize}
Each step has a ground-truth correctness label $\hat y_{i,j} \in \{0,1\}$.

\paragraph{Residualizing the prover signal.}  
To quantify how much information the prover contributes beyond the base model, we compute a nonparametric residual. Specifically, we estimate the conditional mean  
\[
\hat{\mathbb{E}}\big[m_{\mu}(\Delta E^{(i)}_{\mu,j}) \mid \Delta m_{\pi}(E^{(i)}_{\pi,j})\big]
\]  
using kernel regression, and define the residual  
\[
r_{i,j} = m_{\mu}(\Delta E^{(i)}_{\mu,j}) - \hat{\mathbb{E}}\big[m_{\mu}(\Delta E^{(i)}_{\mu,j}) \mid \Delta m_{\pi}(E^{(i)}_{\pi,j})\big].
\]
This residual removes (possibly nonlinear) dependence of the prover’s signal on the base signal, leaving the incremental component unique to the prover. We provide empirical evidence supporting the validity of this decomposition in Appendix~\ref{app:residual-decompose-validity}.

\paragraph{Alignment.}  
We formally define Alignment as the mutual information between the residual and the ground-truth step labels:
\[
\mathrm{Align} := I(\mathbf{r}; \hat{\mathbf{Y}}).
\]
Here $\mathbf{r}$ is the collection of residuals across all steps and $\hat{\mathbf{Y}}$ the corresponding labels. Intuitively, Alignment measures how much \emph{new} label-relevant information the prover contributes beyond what is already present in the base model’s signal. Larger values correspond to stronger complementary information from the prover.

\subsection{Analysis on the Residual Decomposition of ProcessLID}\label{app:residual-decompose-validity}

\begin{table}[!htbp]
    \centering
    \resizebox{\linewidth}{!}{
        \begin{tabular}{l | cccccc | c}
        \toprule
        \textbf{Method / Base Model} & \textbf{LLAMA-3.1-8B} & \textbf{DS-QW-1.5B} &
        \textbf{DS-QW-7B} & \textbf{DS-LLAMA-8B} &
        \textbf{DS-QW-14B} & \textbf{DS-QW-32B} &
        \textbf{\textit{Average}} \\
        \midrule
        \multicolumn{8}{c}{ProcessBench}\\
        \midrule
        {Cond.-Mean Only} & 80.12 & 73.95 & 75.84 & 65.85 & 77.60 & 74.76 & 74.69 \\
        {w/o Prover}      & 80.44 & 74.70 & 76.09 & 66.43 & 78.20 & 75.45 & 75.22 \\
        {Residual Only}   & 87.18 & \textbf{87.25} & 86.80 & \textbf{84.52} & 88.92 & 87.20 & 86.98 \\
        {ProcessLID (Original)} & \textbf{87.21} & 86.65 & \textbf{86.88} & 84.17 & \textbf{89.13} & \textbf{88.05} & \textbf{87.01} \\
        \bottomrule
        \end{tabular}
    }
    \vspace{5pt}
    \caption{\label{tab:residual-decomp-results}
    Step-level AUROC on {ProcessBench} comparing the full ProcessLID to ablations that isolate the conditional-mean or residual component of the prover signal. The prover is fixed to DS-QW-14B for all base models and formulations. Best results are in \textbf{bold}.}
\end{table}

To verify the validity of the decomposition
\[
m_\mu(\Delta E) \;=\;
\underbrace{\vphantom{r}\,\mathbb{E}\!\left[m_\mu(\Delta E)\mid \Delta m_\pi(E)\right]}_{\text{conditional mean}}
\;+\;
\underbrace{r\,\vphantom{\mathbb{E}\!\left[m_\mu(\Delta E)\mid \Delta m_\pi(E)\right]}}_{\text{residual}}\!,
\]
we compare ProcessLID \big($\Delta m_\pi(E_{\pi,j}) + \alpha\,m_\mu(\Delta E_{\mu,j})$\big) against three targeted variants on ProcessBench using the step-level experiment described in Section \ref{sec:step-output-level-exp}:

\begin{enumerate}[topsep=0pt,itemsep=0ex,partopsep=0ex,parsep=1ex,leftmargin=*]
    \item \textit{{Cond.-Mean Only}} replaces the prover term with the estimated conditional mean, removing any residual contribution:
    \[
    \Delta m_\pi(E_{\pi,j}) \;+\; \alpha\,\widehat{\mathbb{E}}\!\left[m_\mu(\Delta E_{\mu,j}) \,\middle|\, \Delta m_\pi(E_{\pi,j})\right].
    \]
    \item \textit{{Residual Only}} keeps only the residual component $r_j$ added to the base signal:
    \[
    \Delta m_\pi(E_{\pi,j}) \;+\; \alpha\, r_j.
    \]
    \item \textit{w/o Prover} removes the prover entirely and uses the base signal alone:
    \[
    \Delta m_\pi(E_{\pi,j}).
    \]
\end{enumerate}

Including \textit{w/o Prover} provides a more informative baseline: it isolates the value of any prover-derived information and clarifies whether improvements stem from the conditional-mean, the residual, or simply from the base model’s signal.

Table \ref{tab:residual-decomp-results} shows that \textit{{Cond.-Mean Only}} suffers a substantial drop ($7$–$18$ AUROC below ProcessLID) and performs on par with\textit{ {w/o Prover}}. This indicates that the conditional-mean component of the prover’s signal adds little label-relevant information beyond what is already captured by the base signal $\Delta m_\pi(E)$. In contrast, \textit{{Residual Only} }matches the full ProcessLID and occasionally slightly exceeds it, demonstrating that the {incremental}, base-model orthogonal component $r$ is the part of the prover signal that carries most of the added discriminative power. These results empirically validate the decomposition and justify focusing on the residual as the primary source of complementary information.

\subsection{Additional Alignment-Separability Analysis Results}\label{app:align-sep-results}
\begin{figure}[!htbp]
  \centering

  \includegraphics[width=.49\linewidth]{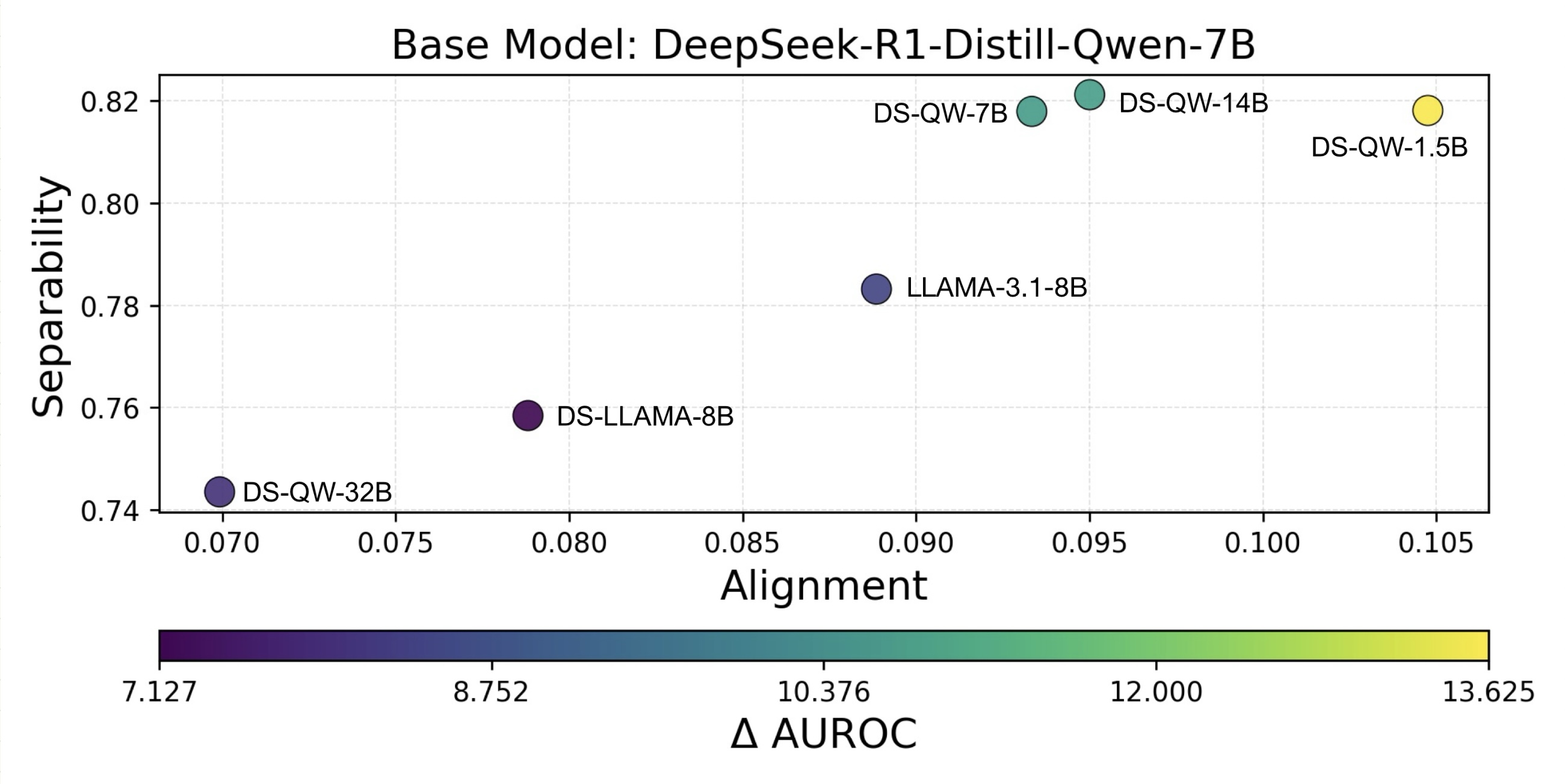}\hfill
  \includegraphics[width=.49\linewidth]{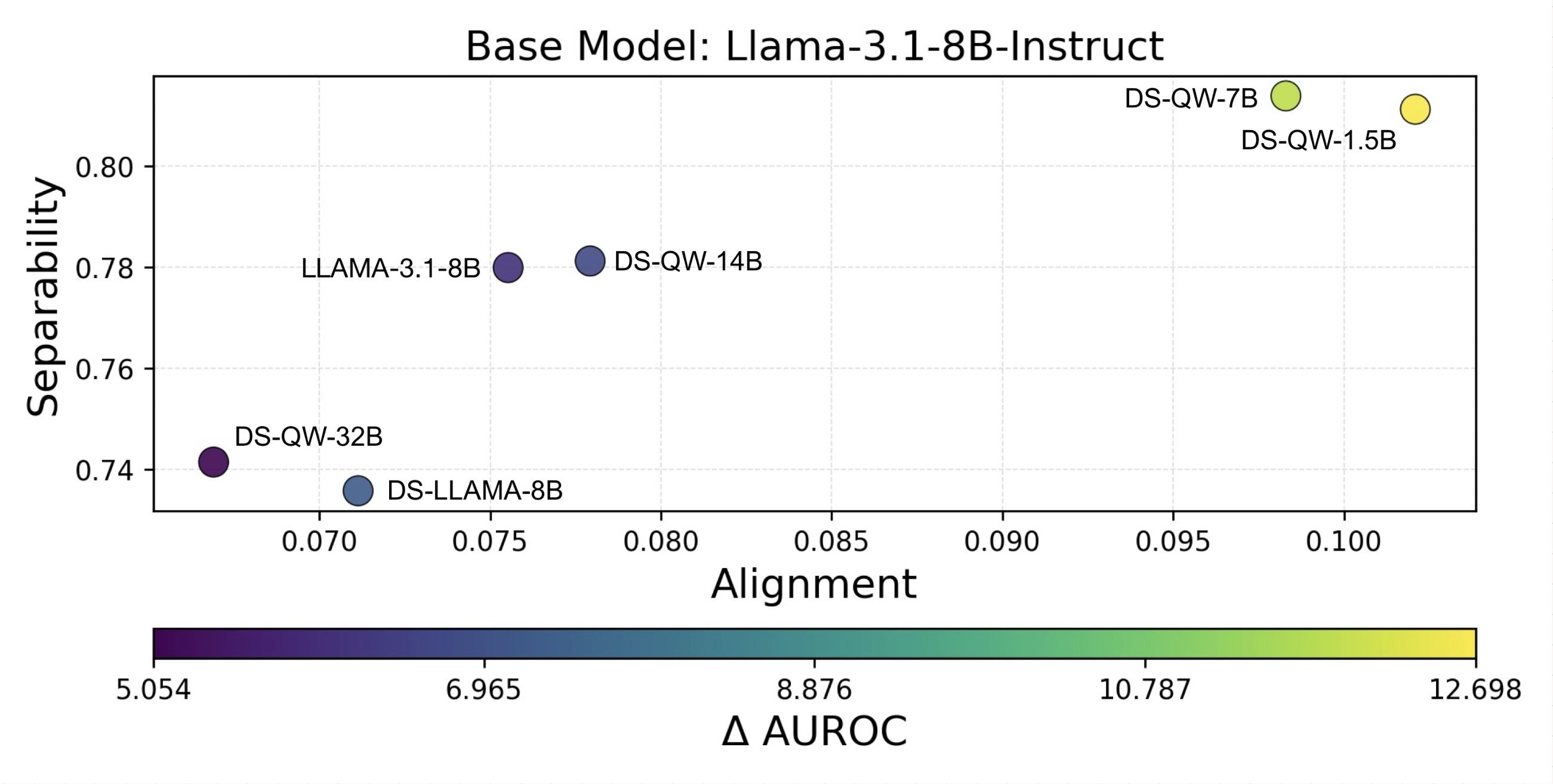}\\[4pt]

  \includegraphics[width=.49\linewidth]{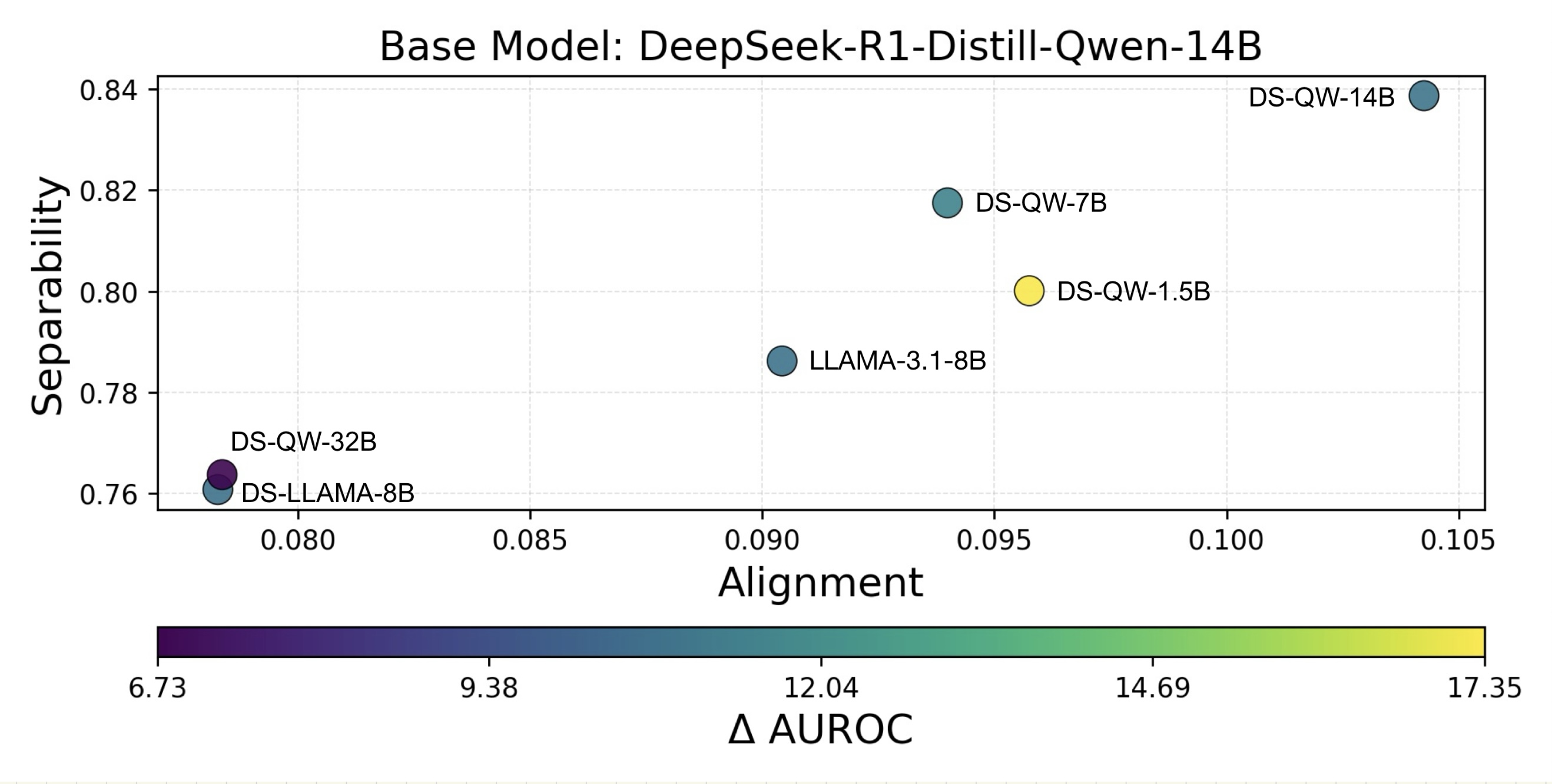}\hfill
  \includegraphics[width=.49\linewidth]{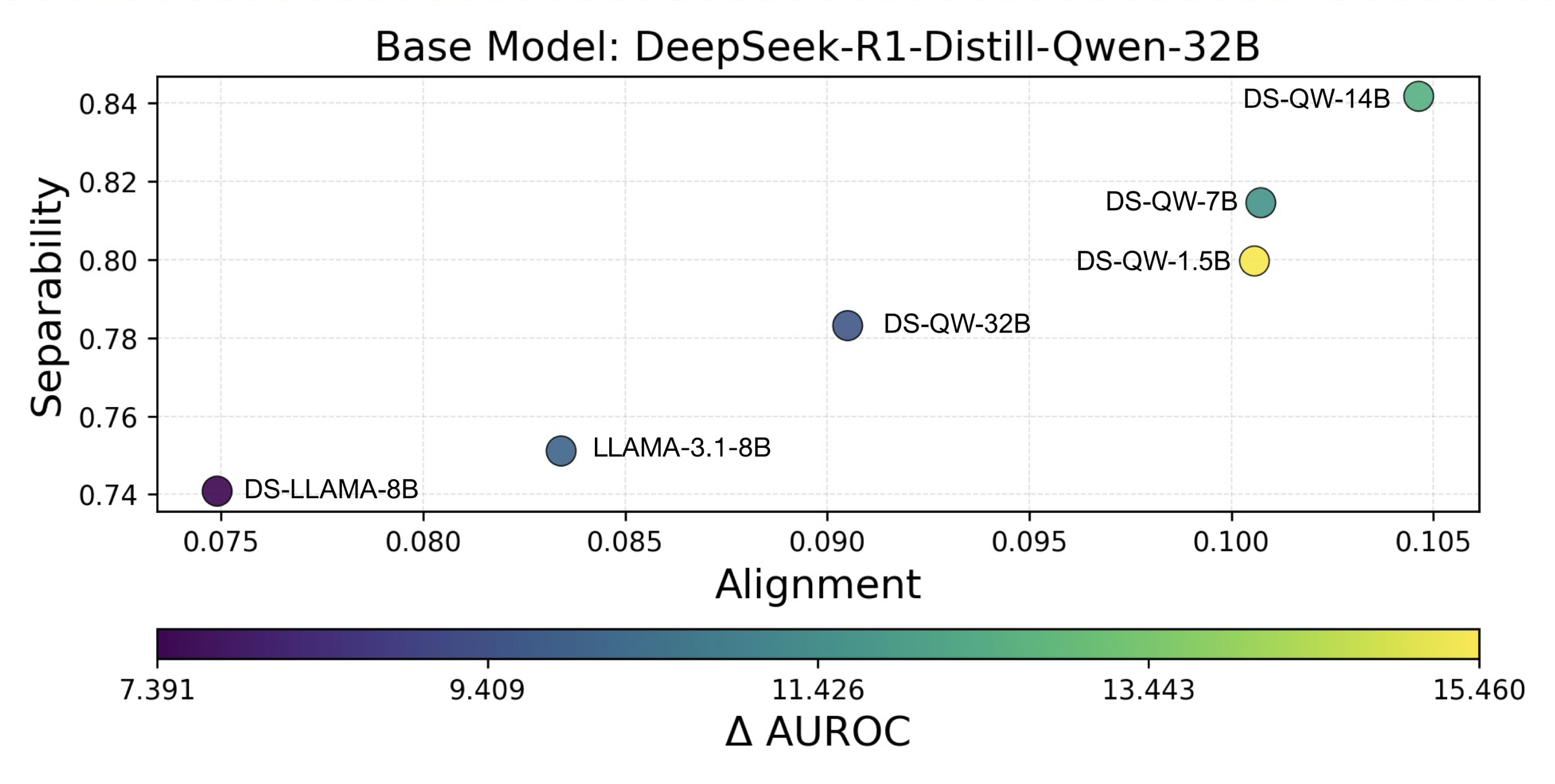}\\[4pt]

  \caption{\label{fig:add-align-sep} AUROC gain for candidate prover models $\mu$ as a function of Alignment (x-axis) and Separability (y-axis), with the base model fixed. Each point is labeled by $\mu$; point color encodes the AUROC gain contributed by that prover. The accompanying color bar provides the mapping from color to the numeric AUROC gain (darker = smaller gain, brighter = larger gain)}
\end{figure}

Figure \ref{fig:add-align-sep} presents the alignment-separability analysis results for the additional four base models described in section \ref{sec:align-sep}.

\end{document}